\documentclass[11pt,a4paper]{article}
\usepackage{polyu-vclab}
\usepackage{amsmath,booktabs,multirow,tabularx,placeins}
\usepackage[numbers,sort&compress]{natbib}
\usepackage{xurl}

\hypersetup{
  pdftitle={GICE: Generalized Image Contrast Enhancement with Diffusion Priors},
  pdfauthor={Ruodai Cui, Shuaizheng Liu, Rongyuan Wu, Lei Zhang}
}
\newcommand{\eg}{\textit{e.g.}}
\setEyebrow{PolyU VCLab\,\textbullet\,Preprint 2026}
\papertitle{GICE: Generalized Image Contrast Enhancement\\with Diffusion Priors}
\paperauthors{%
  Ruodai~Cui\affilmark{1}\quad
  Shuaizheng~Liu\affilmark{1,2}\quad
  Rongyuan~Wu\affilmark{1,2}\quad
  Lei~Zhang\affilmark{1,2}\correspondmark, \textit{Fellow, IEEE}%
}
\paperaffil{%
  \affilmark{1}\,Department of Computing, The Hong Kong Polytechnic University\quad
  \affilmark{2}\,OPPO Research Institute%
}
\papernotes{%
  \correspondmark\,Corresponding author: Lei Zhang
  (\href{mailto:cslzhang@comp.polyu.edu.hk}{cslzhang@comp.polyu.edu.hk}).\\
  \{\href{mailto:ruodai.cui@connect.polyu.hk}{ruodai.cui},
  \href{mailto:shuaizheng.liu@connect.polyu.hk}{shuaizheng.liu},
  \href{mailto:rong-yuan.wu@connect.polyu.hk}{rong-yuan.wu}\}@connect.polyu.hk%
}
\paperbadges{\vclabbadgesolid{Code and Model}{https://github.com/PolyU-VCLab/GICE}}

\begin{document}
\maketitleVCLab

\begin{vclabAbstract}
\noindent\textbf{Abstract.}\;
Real-world photographs often exhibit mixed contrast degradations induced by challenging illumination conditions (\eg, low light, backlighting, and over-exposure), together with local corruptions such as noise, blur, and compression artifacts, reducing visibility and obscuring fine image details. Most existing methods target a single enhancement setting, which, however, often leads to brittle behavior when multiple degradations coexist within an image. In this work, we present \textbf{G}eneralized \textbf{I}mage \textbf{C}ontrast \textbf{E}nhancement (\textbf{GICE}), a unified framework that addresses diverse contrast degradations while recovering realistic structures and details. Specifically, we cast generalized contrast enhancement as a conditional image generation problem and introduce an exposure-aware decomposition module that separates the input into complementary exposure-variant and exposure-invariant components. The decomposition is learned through multi-exposure supervision and real-world degradation augmentation, enabling robust separation of information requiring contrast correction from structures and textures requiring preservation. We further develop a layer-adaptive conditioning mechanism that adjusts the contributions of the two components across diffusion layers, effectively balancing global contrast correction and local detail reconstruction. Finetuned on a pretrained SD-Turbo model, GICE performs efficient one-step refinement and employs trainable VAE skip modules to compensate for fine-detail loss during latent compression. Extensive experiments demonstrate that GICE generalizes well across diverse lighting conditions and consistently outperforms previous task-specific models. The code and model are available at \url{https://github.com/PolyU-VCLab/GICE}.
\end{vclabAbstract}


\section{Introduction}
\label{sec:intro}

Modern digital imaging devices have achieved great progress in sensors and lenses~\cite{Wu2024imaging_devices}. However, real-world photographs still frequently suffer from challenging illumination conditions, such as low-light~\cite{hai2023r2rnet}, backlit~\cite{liang2023CLIP-LIT} and over-exposure~\cite{cao2020overexposure}, resulting in insufficient dynamic range and poor contrast. Existing contrast enhancement methods are often designed to address each individual task, such as low-light image enhancement (LLIE)~\cite{hai2023r2rnet, jiang2024lightendiffusion, Li2023uhdll, wang2023exposurediffusion, feng2024difflight, chobola2024colie}, backlit image enhancement (BIE)~\cite{liang2023CLIP-LIT, lv2022backlitnet, akai2023backlit} and exposure correction (EC)~\cite{li_2024_cvpr_csec, ruodai2024uec, huang2022FECNet, eyiokur2022exposure, wang2022lcdp}, without considering that in practice an image can be degraded by multiple factors; for example, an image can have both low-light regions and over-exposure regions to be enhanced. In addition, low-contrast images can be corrupted by noise, blur, and JPEG compression simultaneously, making image contrast enhancement more challenging in practice.

\begin{figure}[!htbp]
    \centering
    \begin{tabularx}{\linewidth}{@{}*{6}{>{\centering\arraybackslash}X}@{}}
        Input & Reti-Diff & Ex-Slot & RAVE & UNICE & Ours
    \end{tabularx}\par\smallskip
    \includegraphics[width=\linewidth]{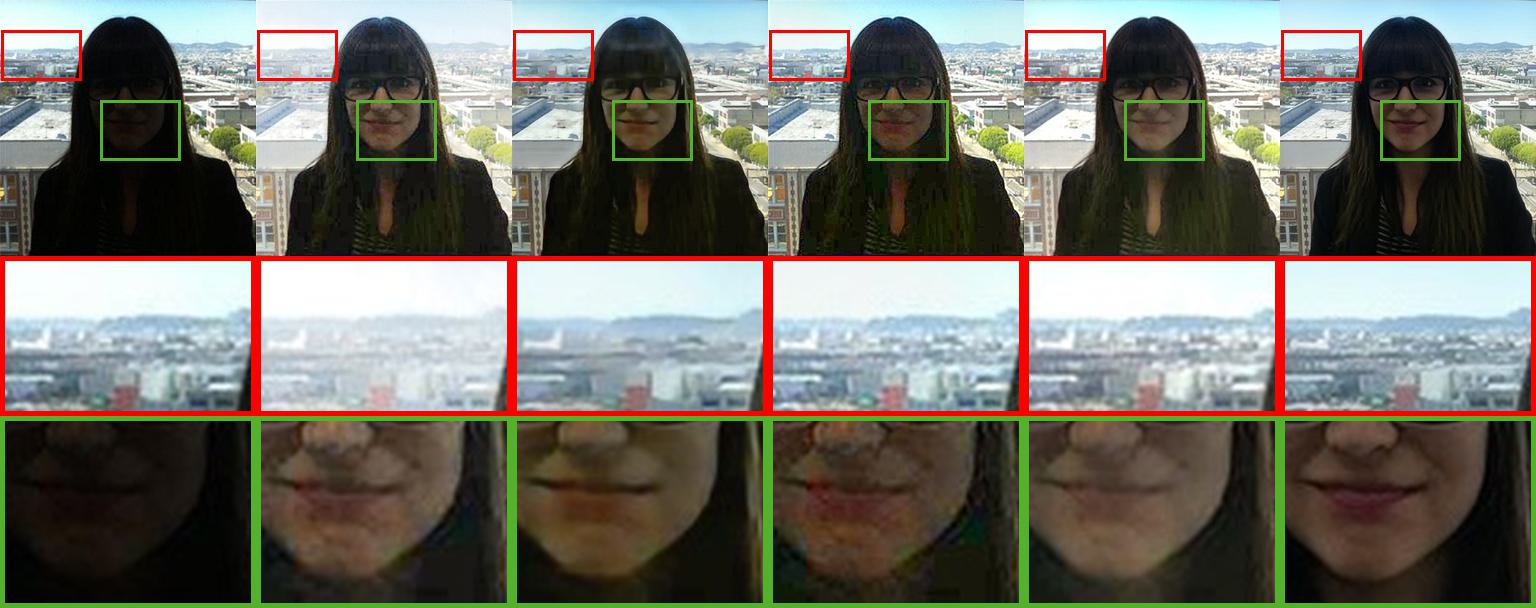}
\caption{Challenges of image contrast enhancement in the real world. The example is from the backlit dataset~\cite{liang2023CLIP-LIT}, which does not have GT. The image contains both dark (in green box) and over-exposed regions (in red box). All methods are retrained on the same dataset and setting for fair comparison. We see that existing methods either amplify structural artifacts (Reti-Diff~\cite{he2025Reti-Diff}) or achieve limited improvement in visibility and details (Ex-Slot~\cite{jung2025Exposureslot}, RAVE~\cite{Gaintseva2024RAVE}, UNICE~\cite{ruodai2025UNICE}), while our GICE improves both dark and bright regions with higher structural fidelity and richer details.}
    \label{fig:1st_demo}
\end{figure}

Fig.~\ref{fig:1st_demo} presents an example scenario where the foreground is dark and affected by noise and JPEG compression, while the background remains bright. Existing methods fail to address these issues effectively. For instance, Reti-Diff~\cite{he2025Reti-Diff} enhances visibility but amplifies structural artifacts, whereas other approaches achieve only limited improvement in visibility and details.
In addition to the above-mentioned problem, existing contrast enhancement methods~\cite{hai2023r2rnet, liang2023CLIP-LIT} are mostly trained on task-specific and small-scale data, hence having very limited generalization performance. For example, an LLIE model trained on the LSRW dataset~\cite{hai2023r2rnet} can perform poorly on other LLIE datasets (\eg, UHDLL~\cite{Li2023uhdll}), not to mention on other tasks such as BIE and EC. One of the reasons for the lack of generality lies in the fact that building training pairs in real-world contrast enhancement tasks is very difficult and costly, making large-scale training data unavailable.

In this work, we address the above issues by presenting a \textbf{G}eneralized \textbf{I}mage \textbf{C}ontrast \textbf{E}nhancement model, namely \textbf{GICE}. Generalized enhancement requires balancing several potentially conflicting objectives. Enhancing under- and over-exposed regions involves different corrections, while improving contrast may amplify noise and suppressing noise may remove fine structures or introduce stair-step and blocking artifacts. Directly handling these objectives within a shared representation therefore makes it difficult to balance contrast correction, degradation removal, and structure preservation.

Our key idea is to cast generalized contrast enhancement as a conditional image generation problem by leveraging a pre-trained diffusion model, more specifically Stable Diffusion (SD)~\cite{Rombach2022SD}. Previous studies show that different layers and pathways of diffusion U-Nets encode complementary spatial, frequency, and semantic information~\cite{si2024freeu,tang2023emergent,luo2023diffusionhyperfeatures}. However, this layer-wise property remains underexplored for contrast enhancement, where appearance correction and structure reconstruction require different information. Moreover, the diffusion prior is degradation-agnostic, so na\"ive conditioning on degraded inputs may produce unstable corrections under mixed degradations. We therefore learn an additive exposure-aware decomposition from multi-exposure observations without imposing a predefined image formation model. The exposure-variant component captures exposure-related appearance and degradation patterns, while the exposure-invariant residual preserves stable scene structures. Both components are encoded at multiple resolutions and adaptively injected into different U-Net layers, enabling efficient single-step refinement of image contrast and fine textures while preserving structural fidelity.

To train our model, we collect a large scale of multi-exposure sequence (MES) data from multiple high dynamic range (HDR) sources, including AODRAW~\cite{li2024AODRaw}, FiveK~\cite{bychkovsky2011fivek}, HDRP~\cite{hasinoff2016HDRP}, PASCAL-RAW~\cite{omid2014pascalraw}, PPR10K~\cite{jie2021PPR10K}, RAISE~\cite{dang2015raise}, and RAW-NOD~\cite{morawski2022RAWNOD}. Since these data vary mainly in exposure but lack local structure degradations such as noise or blur, we augment them with real-world image degradation pipelines~\cite{wang2021realesrgan,zhu2023ire,vo2023starsrgan} to simulate these effects, enabling robust learning for real-world scenarios where multiple degradations coexist. For evaluation, we test GICE across multiple real-world datasets to verify its effectiveness and generalization performance, demonstrating its superiority over existing state-of-the-art contrast enhancement methods.

Our contributions are summarized as follows. First, we introduce an exposure-aware decomposition framework that separates an image into an exposure-variant component and an exposure-invariant residual using multi-exposure supervision, without relying on a predefined decomposition model. Second, we design a layer-adaptive conditioning mechanism to inject the decomposed components into different layers of a pretrained diffusion network, allowing each layer to select the information appropriate for contrast correction or structure reconstruction. Extensive experiments demonstrate that our proposed GICE achieves significantly higher perceptual quality and generalization performance over existing methods.

\section{Related Work}
\label{sec:related}

\subsection{Image Contrast Enhancement}

Image contrast enhancement aims to recover visually pleasing and perceptually faithful images from observations with undesirable illumination or exposure. Existing studies mainly address low-light image enhancement (LLIE)~\cite{hai2023r2rnet, jiang2024lightendiffusion, Li2023uhdll, Zero-DCE++, wang2023exposurediffusion, feng2024difflight, chobola2024colie, wang2019underexposed, xu2023llie, wu2023llie, yang2023implicit, wang2023fourllie}, improper-exposure correction~\cite{li_2024_cvpr_csec, ruodai2024uec, huang2022FECNet, eyiokur2022exposure, afifi2021msec, huang2023sample_relationship, wang2022lcdp, huang2022exposure_normalization}, and backlit image enhancement~\cite{liang2023CLIP-LIT, lv2022backlitnet, ueda2020backlit, akai2023backlit, zhao2021backlit}.
A large body of LLIE research focuses on priors and representations tailored to dark images. Classical Retinex theory~\cite{Land1971Retinex, Land1977Retinex} decomposes an observed image into reflectance and illumination components, inspiring illumination-estimation methods such as LIME~\cite{guo2016lime} and learning-based approaches~\cite{wei2018deep, Wu2022URetinexNet, cai2023retinexformer}. Other methods directly learn enhancement functions from data. Zero-DCE~\cite{Guo2020ZeroDCE} formulates enhancement as image-specific curve estimation without paired references, while EnlightenGAN~\cite{Jiang2021EnlightenGAN} adopts unpaired adversarial learning. Recent studies further employ frequency information~\cite{Li2023uhdll, wang2023fourllie}, structural guidance~\cite{xu2023llie}, semantic knowledge~\cite{wu2023llie}, and implicit neural representations~\cite{yang2023implicit}.

Exposure-correction methods address images captured with inappropriate camera exposure and handle diverse intensity distributions. Representative approaches investigate multi-scale correction~\cite{afifi2021msec}, spatial-frequency interaction~\cite{huang2022FECNet}, exposure normalization and compensation~\cite{huang2022exposure_normalization}, sample relationships~\cite{huang2023sample_relationship}, local color-distribution priors~\cite{wang2022lcdp}, and unsupervised learning~\cite{ruodai2024uec}.
Backlit image enhancement has also been studied as a specialized task~\cite{lv2022backlitnet, ueda2020backlit, akai2023backlit, zhao2021backlit}. Backlit photographs commonly contain bright backgrounds and dark foreground subjects, requiring spatially varying adjustment. Learning-based approaches such as CLIP-LIT~\cite{liang2023CLIP-LIT} employ high-level semantic priors to guide enhancement.

Recent all-in-one image restoration methods use shared models to handle multiple degradation types. Representative approaches include prompt-driven restoration~\cite{potlapalli2024promptir}, degradation-aware representation learning~\cite{ma2023prores}, vision-language-based degradation control~\cite{luo2024daclip}, instruction-guided restoration~\cite{conde2024instructir}, autonomous restoration agents~\cite{chen2024restoreagent}, and diffusion-based unified restoration~\cite{jiang2024autodir, zheng2024selective}. General-purpose architectures such as SwinIR~\cite{liang2021swinir} and deep generalized unfolding networks~\cite{mou2022dgun} also support multiple restoration tasks within a shared architecture.

\subsection{Diffusion-Based Image Contrast Enhancement}

Diffusion models have been extended from image synthesis to image restoration by conditioning iterative denoising on degraded observations. For LLIE, representative diffusion-based methods include PyDiff~\cite{Zhou2023PyDiff}, diffLL~\cite{jiang2023diffll}, ExposureDiffusion~\cite{wang2023exposurediffusion}, Diff-Retinex~\cite{Yi2023DiffRetinex}, LightenDiffusion~\cite{jiang2024lightendiffusion}, DiffLight~\cite{feng2024difflight}, GSAD~\cite{Hou2024GSAD}, and ReDDiT~\cite{Lan2025ReDDiT}.
Existing approaches condition the diffusion process on low-light observations, structural representations, or illumination-related components. PyDiff~\cite{Zhou2023PyDiff} introduces a pyramid diffusion formulation with global correction. diffLL~\cite{jiang2023diffll} performs diffusion in the wavelet domain to model frequency components, while GSAD~\cite{Hou2024GSAD} incorporates global structure awareness to preserve structural consistency.

Several methods combine diffusion models with illumination-oriented priors. Diff-Retinex~\cite{Yi2023DiffRetinex} integrates Retinex decomposition with generative diffusion. LightenDiffusion~\cite{jiang2024lightendiffusion} introduces latent-Retinex diffusion for unsupervised enhancement, while ExposureDiffusion~\cite{wang2023exposurediffusion} learns appropriate exposure for low-light inputs.
Researchers have also investigated accelerated sampling and distillation, including DDIM~\cite{Song2020DDIM}, DPM-Solver~\cite{Lu2022DPMSolver}, progressive distillation~\cite{Salimans2021PD}, and consistency models~\cite{Song2023Consistency}. In image restoration, ReDDiT~\cite{Lan2025ReDDiT} develops efficient diffusion-based low-light enhancement. One-step diffusion methods such as SINSR~\cite{wang2024sinsr} and OSEDiff~\cite{wu2024OSEDiff} further compress diffusion priors into efficient inference pipelines.

\begin{figure}[!htbp]
    \centering
    \includegraphics[width=\linewidth]{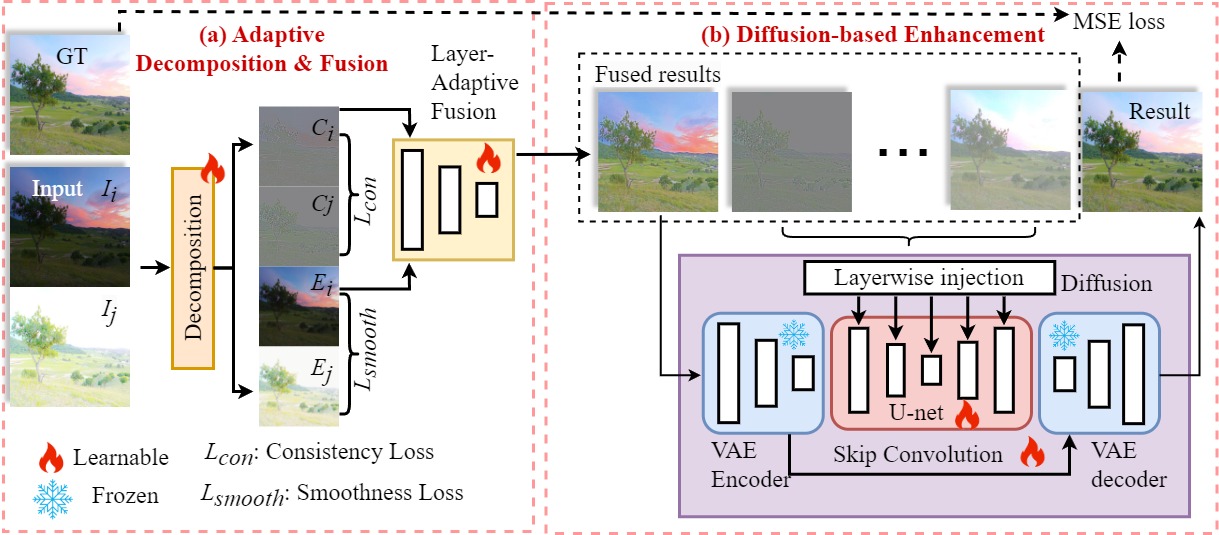}
    \caption{Overview of the GICE framework. Notations are defined in Sec.~\ref{sec:method}. (a) Exposure-aware Decomposition separates the input into an exposure-variant component and a complementary exposure-invariant residual, disentangling appearance variations from stable scene structures. (b) Diffusion-based Enhancement adaptively injects multi-scale features from both components into different U-Net layers, and performs efficient one-step refinement with learnable prompts and VAE skip convolutions for contrast correction and detail preservation.}
    \label{fig:framework}
\end{figure}

\section{Methodology}
\label{sec:method}

Fig.~\ref{fig:framework} presents an overview of the proposed \textbf{G}eneralized \textbf{I}mage \textbf{C}ontrast \textbf{E}nhancement (\textbf{GICE}) framework, which consists of two modules: an exposure-aware decomposition network $\mathcal{D}$ and a diffusion-based enhancement network $\mathcal{G}$.
We learn a task-oriented representation directly from multi-exposure observations without imposing a predefined image formation model, such as Retinex decomposition.
Given an input image $I$, the decomposition network predicts an exposure-variant component $E=\mathcal{D}(I)$, and the exposure-invariant residual is computed as $C=I-E$. The component $E$ captures spatially varying intensity, contrast, and degradation patterns associated with exposure changes, while $C$ preserves scene content that remains stable across exposure levels.

The model encodes both components at multiple resolutions and adaptively injects them into different layers of a pretrained diffusion network.
The enhancement module is defined as:
\begin{equation}
\label{eq:enh_module}
\mathcal{G}=\{\Phi(\cdot),\mathbf{p},\widetilde{\mathrm{VAE}},\mathrm{U\mbox{-}Net}\},
\end{equation}
where $\Phi(\cdot)$ denotes the proposed layer-adaptive feature injection module, $\mathbf{p}$ is a learnable prompt embedding, $\widetilde{\mathrm{VAE}}$ is a frozen pretrained VAE augmented with trainable skip convolution modules, and the U-Net is adapted for efficient one-step enhancement.
The decomposition and enhancement modules are jointly optimized in an end to end manner.

\subsection{Exposure-Aware Decomposition}
\label{sec:decomposition}

Images of the same scene captured at different exposure levels share the underlying scene content but differ in brightness, local contrast, visible details, noise levels, and saturation.
Rather than explicitly assigning these variations to illumination or reflectance, we predict an exposure-variant component and derive a complementary exposure-invariant residual from the input.
For each observation $I_k$, $\mathcal{D}$ predicts an exposure-variant component $E_k$ that captures spatially coherent variations in intensity, contrast, and exposure-related degradations.
The corresponding residual $C_k$ preserves structures that remain stable across exposures, including object boundaries, textures, and semantic content.
Unlike conventional degradation residuals, $C_k$ is neither constrained by sparsity nor interpreted as an explicit noise or degradation map.
This flexibility allows the decomposition to model real exposure-related effects, such as noise, clipping, and compression artifacts, without requiring a physical image formation model.

\subsubsection{Training Data Construction}
We use multi-exposure sequences (MES) to train the decomposition network.
Given an HDR raw image, we synthesize an MES $\{I_1,I_2,\ldots\}$ by varying the exposure settings.
We then apply multi-exposure fusion (MEF) to obtain a pseudo ground-truth image $I_{\mathrm{gt}}$, following~\cite{afifi2021msec,ruodai2025UNICE}.
\textbf{Appendix~\ref{appendix:data}} describes the MES synthesis and pseudo-GT generation processes.

During training, we construct triplets $(I_i,I_j,I_{\mathrm{gt}})$, where $I_i$ and $I_j$ depict the same scene at different exposure levels, and $I_{\mathrm{gt}}$ is the corresponding fused pseudo-GT.
The paired observations may contain exposure-dependent degradations, including sensor noise, quantization or JPEG artifacts, blur, under-exposed regions, and saturated or clipped highlights.
The paired observations $(I_i,I_j)$ supervise the learning of exposure-variant and exposure-invariant representations, whereas $I_{\mathrm{gt}}$ supervises only the final enhancement output.
This separation prevents the decomposition network from directly approximating the fused target and encourages it to identify exposure-stable information shared across observations.
The pseudo-GT aggregates complementary information from the MES for reconstructing contrast, color, and fine details.

\subsubsection{Network Architecture}
As shown in Fig.~\ref{fig:framework}, $\mathcal{D}$ is a lightweight fully convolutional network with four $3\times3$ convolutional layers that preserve the input resolution. During training, it is deployed in a Siamese configuration with shared weights to process two exposures of the same scene; at inference time, only one branch is used. The network predicts the three-channel exposure-variant component $E_k$, while the complementary residual is obtained deterministically as $C_k=I_k-E_k$. Detailed architectural specifications are provided in \textbf{Appendix~\ref{appendix:decomposition_architecture}}.

\subsubsection{Decomposition Objectives}
Given a training pair $(I_i,I_j)$, the shared decomposition network predicts $E_i$ and $E_j$, and the corresponding residuals $C_i$ and $C_j$ are derived.
Because the two components preserve the complete input by construction, no reconstruction loss is required.
We optimize the decomposition network using smoothness and cross-exposure consistency objectives.
Exposure changes typically vary smoothly within locally homogeneous regions.
We impose an edge-aware smoothness constraint on $E$:
\begin{equation}
\label{eq:smooth_loss}
\mathcal{L}_{\mathrm{smooth}}
=
\left\|W_i\odot\nabla E_i\right\|_1
+
\left\|W_j\odot\nabla E_j\right\|_1,
\end{equation}
where the edge-aware weight is defined as:
\begin{equation}
\label{eq:edge_weight}
W_k=\exp\!\left(-\kappa\left\|\nabla I_k\right\|_1\right).
\end{equation}
Here, $\nabla$ denotes the spatial gradient operator and $\odot$ denotes element-wise multiplication.
The edge-aware weights reduce smoothing near strong image boundaries.
This constraint maintains the spatial coherence of $E$ while preserving exposure-dependent transitions around saturated regions and high-contrast boundaries.
Because $I_i$ and $I_j$ depict the same scene, their exposure-invariant residuals should remain consistent.
We define the consistency loss as:
\begin{equation}
\label{eq:con_loss}
\mathcal{L}_{\mathrm{con}}
=
\left\|
C_i-C_j
\right\|_1.
\end{equation}
This objective encourages $C_i$ and $C_j$ to retain exposure-stable structural information.
The overall decomposition objective is:
\begin{equation}
\label{eq:decomp}
\mathcal{L}_{\mathrm{decomp}}
=
\lambda_{\mathrm{smooth}}\mathcal{L}_{\mathrm{smooth}}
+
\lambda_{\mathrm{con}}\mathcal{L}_{\mathrm{con}}.
\end{equation}
We empirically set $\lambda_{\mathrm{smooth}}=0.1$ and $\lambda_{\mathrm{con}}=1$. The learned decomposition is visualized and analyzed in Sec.~\ref{sec:decomposition_results}.

\subsection{Diffusion-Based Enhancement}
\label{sec:diffusion}

The decomposed components condition the enhancement module $\mathcal{G}$ defined in Eq.~\eqref{eq:enh_module}.
Because diffusion layers at different resolutions capture different types of information, we use layer-specific fusion to inject $E$ and $C$ into multiple U-Net layers, as detailed below.

\subsubsection{Multi-Scale Conditional Feature Extraction}
Two lightweight condition encoders, $\mathcal{F}_{E}$ and $\mathcal{F}_{C}$, extract hierarchical features from the exposure-variant component and exposure-invariant residual.
Specifically,
$\{F_E^{\ell}\}_{\ell=1}^{L}=\mathcal{F}_{E}(E)$ and
$\{F_C^{\ell}\}_{\ell=1}^{L}=\mathcal{F}_{C}(C)$,
where $\ell$ indexes the injection layer or feature resolution.

At each layer, learnable convolutional projections map the conditional features to the channel dimensionality of the corresponding diffusion feature:
$\bar{F}_E^{\ell}=P_E^{\ell}(F_E^{\ell})$ and
$\bar{F}_C^{\ell}=P_C^{\ell}(F_C^{\ell})$.
The projected features are resized when necessary to match the spatial resolution of the target U-Net layer.

\subsubsection{Layer-Adaptive Fusion and Injection}
Let $H^{\ell}$ denote the intermediate diffusion feature at layer $\ell$.
A layer-specific gating module predicts the fusion logits:
\begin{equation}
\label{eq:logits}
[a_E^{\ell},a_C^{\ell}]
=\mathcal{A}_{\ell}\big([H^{\ell},\bar{F}_E^{\ell},\bar{F}_C^{\ell}]\big),
\end{equation}
where $[\cdot]$ denotes channel-wise concatenation.
A softmax produces the normalized coefficients:
\begin{equation}
\label{eq:softmax}
[\alpha_E^{\ell},\alpha_C^{\ell}]
=\operatorname{Softmax}\big([a_E^{\ell},a_C^{\ell}]\big),
\end{equation}
with $\alpha_E^{\ell}+\alpha_C^{\ell}=1$.

The fused condition at layer $\ell$ is:
\begin{equation}
\label{eq:fusion}
Q^{\ell} = \alpha_E^{\ell} \odot \bar{F}_E^{\ell} + \alpha_C^{\ell} \odot \bar{F}_C^{\ell}.
\end{equation}
A residual adapter injects the fused condition into the diffusion feature as:
\begin{equation}
\label{eq:inject}
\widetilde{H}^{\ell} = H^{\ell} + \eta_{\ell} Z_{\ell}(Q^{\ell}),
\end{equation}
where $Z_{\ell}$ is a zero-initialized convolutional layer and $\eta_{\ell}$ represents the learnable layer-wise injection strength.
The zero initialization preserves the pretrained diffusion prior at the beginning of fine-tuning process.

The layer-adaptive mechanism allows different diffusion layers to select appropriate conditioning information.
Layers responsible for global tone and contrast can emphasize the exposure component, while high-resolution layers can rely more on the invariant residual to preserve structures and textures.
The allocation is learned from enhancement supervision rather than manually specified.
We denote the complete set of multi-layer conditions by
$\Phi(E,C)=\{Q^1,Q^2,\ldots,Q^L\}$.

\subsubsection{One-Step Diffusion}
We adopt SD-Turbo~\cite{sauer2023SDturbo} and fix the timestep to $t=1$ for efficient one-step enhancement. A shared learnable prompt embedding $\mathbf{p}$ accesses the pretrained generative prior and maintains compatibility with the cross-attention layers. To compensate for fine-grained details lost during latent compression, we augment the frozen pretrained VAE with trainable skip convolution modules, denoted by $\widetilde{\mathrm{VAE}}$. The input is first encoded as $\mathbf{z}=\widetilde{\mathrm{VAE}}_{\mathrm{enc}}(I)$. Conditioned on the prompt embedding and decomposition features, the U-Net predicts $\widehat{\boldsymbol{\epsilon}}=\epsilon_{\theta}(\mathbf{z},t,\mathbf{p},\Phi(E,C))$. We then update the latent using $\mathbf{z}'=\mathbf{z}-\widehat{\boldsymbol{\epsilon}}$ and reconstruct the enhanced image as $\widetilde{I}=\widetilde{\mathrm{VAE}}_{\mathrm{dec}}(\mathbf{z}')$. We adapt the pretrained U-Net using LoRA~\cite{hu2022lora} while keeping its original parameters frozen. Training jointly updates the LoRA parameters, layer-adaptive fusion modules, condition encoders, prompt embedding, VAE skip convolutions, and decomposition network.

\subsubsection{Enhancement Objective}
The enhanced output is supervised by the fused pseudo GT using the pixel-domain mean squared error as loss:
\begin{equation}
\label{eq:enh}
\mathcal{L}_{\mathrm{enh}}=\|\widetilde{I}-I_{\mathrm{gt}}\|_2^2.
\end{equation}
The complete objective is:
\begin{equation}
\label{eq:total}
\mathcal{L}_{\mathrm{total}}=\mathcal{L}_{\mathrm{decomp}}+\lambda_{\mathrm{enh}}\mathcal{L}_{\mathrm{enh}},
\end{equation}
where $\lambda_{\mathrm{enh}}=1$ in all experiments.
During end-to-end training, $\mathcal{L}_{\mathrm{enh}}$ provides task-level supervision to the decomposition network, encouraging $E$ and $C$ to serve as complementary conditions for exposure correction and detail preservation.

\clearpage

\section{Experiments}
\label{sec:experiments}

\subsection{Experimental Setup}
\label{sec:experimental_setup}

\subsubsection{Implementation Details}
We train the GICE model on the constructed 47,783 data groups. Each group contains seven images synthesized at different exposure levels (\(\pm 3\text{EV}\)) and one pseudo-GT image produced by MEF. To improve robustness, we apply a degradation pipeline~\cite{wang2021realesrgan,zhu2023ire,vo2023starsrgan} to the input images in each group to simulate structural degradation, including noise, blur, and JPEG compression. More details of the training data construction are provided in \textbf{Appendix~\ref{appendix:data}}. Training is conducted on a server with eight NVIDIA A100 GPUs using mixed precision. We use AdamW with an initial learning rate of \(2\times10^{-4}\), cosine decay scheduling with a 10K-step warm-up, weight decay of \(10^{-2}\), a batch size of 16, and 500K training iterations.

\subsubsection{Evaluation Datasets}

To ensure a rigorous evaluation, we select representative datasets for each of the LLIE, BIE and EC sub-tasks using two criteria: images are collected under real-world conditions, and the dataset contains sufficient samples to support statistically reliable comparisons. Following these criteria, we use LSRW~\cite{hai2023r2rnet} and UHDLL~\cite{Li2023uhdll} for LLIE, and BAID~\cite{lv2022backlitnet} and Backlit~\cite{liang2023CLIP-LIT} for BIE. For EC, commonly used benchmarks include SICE~\cite{cai2018sice}, MSEC~\cite{afifi2021msec}, and LCDP~\cite{wang2022lcdp}. Since MSEC~\cite{afifi2021msec} and LCDP~\cite{wang2022lcdp} are rendered from the FiveK~\cite{bychkovsky2011fivek}, which overlaps with our training data, we use SICE~\cite{cai2018sice} in the experiments.

\subsubsection{Compared Methods}

For LLIE, we compare with DiffLL~\cite{jiang2023diffll}, DReti++~\cite{yi2025Diff-Retinex++}, Reti-Diff~\cite{he2025Reti-Diff}, ReDDiT~\cite{Lan2025ReDDiT}, and Multinex~\cite{multinex2026}. For EC, we compare with Ex-Slot~\cite{jung2025Exposureslot}, CSEC~\cite{li_2024_cvpr_csec}, CoTF~\cite{li2024cotf}, LCDPNet~\cite{wang2022lcdp}, and FECNet~\cite{huang2022FECNet}. For BIE, we compare with RAVE~\cite{Gaintseva2024RAVE} and CLIP-LIT~\cite{liang2023CLIP-LIT}. Since dedicated BIE methods are relatively few, we also compare with several LLIE methods on this sub-task. In addition, we include recently developed unified image restoration/enhancement methods, namely Bi-Bridge~\cite{bibridge2026}, AutoDIR~\cite{jiang2024autodir}, and UNICE~\cite{ruodai2025UNICE}, for comparison.

\subsubsection{Experiment Settings}
This work focuses on robust and generalizable image enhancement; therefore, we primarily conduct out-of-domain experiments. Specifically, for each sub-task, training is performed on one dataset and testing is performed on a different dataset. Considering that some models compared are small, for a more fair comparison, we adjust their channel configurations to increase the parameter count to approximately $1.2\text{B}$, comparable to larger models and GICE ($1.1\text{B}$). These enlarged variants are denoted by ``*'' in the experiments. In addition, for those models that do not include components for repairing structural degradation, we pair them with a diffusion-based image restoration model, PiSA-SR~\cite{sun2024pisasr}, which is retrained on our dataset, to improve detail recovery. These variants are denoted by ``$\dagger$'' in the experiments.

\subsubsection{Evaluation Metrics}
We use both full-reference (FR) and no-reference (NR) metrics for evaluation, including  PSNR~\cite{psnr_definition}, SSIM~\cite{wang2004ssim}, LPIPS~\cite{zhang2018lpips}, DISTS~\cite{ding2020dists}, ARNIQA~\cite{agnolucci2024arniqa}, MUSIQ~\cite{ke2021musiq}, CLIP-IQA+~\cite{wang2023clipiqa}, and MANIQA~\cite{yang2022maniqa}. In addition, a user study is conducted, which is detailed in \textbf{Appendix~\ref{appendix:user_study}}.

\subsection{Experimental Results}
\label{sec:experimental_results}

\begin{table}[!htbp]
    \centering
    \caption{Quantitative comparisons on the LLIE task. Tr./Te. denote the training/testing datasets. LPI (\textit{resp.} DIS, ARN, MUS, CIQA, MAN) denotes LPIPS (\textit{resp.} DISTS, ARNIQA, MUSIQ, CLIP-IQA+, MANIQA). Symbols $\uparrow$ and $\downarrow$ indicate that a higher or lower value is better. \textbf{Bold} and \underline{Underlined} numbers indicate the best and second-best results among all methods evaluated on the same test set, including both training settings. Symbols ``*'' and ``$\dagger$'' mark larger variants and those variants coupled with PiSA-SR~\cite{sun2024pisasr}.}
    \label{tab:quantitative_LLIE}
    {\setlength{\tabcolsep}{5.2pt}\resizebox{\linewidth}{!}{%
    \begin{tabular}{l|l|lcccccccc}
        \toprule
        Tr. & Te. & Method & PSNR $\uparrow$ & SSIM $\uparrow$ & LPI. $\downarrow$ & DIS. $\downarrow$ & ARN. $\uparrow$ & MUS. $\uparrow$ & CIQA. $\uparrow$ & MAN. $\uparrow$ \\
        \midrule
        \multirow{5}{*}{\rotatebox{90}{LSRW}} & \multirow{22}{*}{\rotatebox{90}{UHDLL}}
        & DiffLL              & 19.89 & 0.8900 & 0.1395 & 0.1202 & 0.4975 & 47.98 & 0.5022 & 0.3871 \\
        &  & DReti++       & 20.58 & 0.8916 & 0.1268 & 0.1223 & 0.5310 & 45.38 & 0.5062 & 0.4095 \\
        &  & Reti-Diff         & 20.87 & 0.8871 & 0.1368 & 0.1248 & 0.5241 & 46.66 & 0.5112 & 0.4134 \\
        &  & ReDDiT            & 21.31 & 0.8925 & 0.1084 & 0.1149 & 0.5289 & 48.44 & 0.5299 & 0.3982 \\
        &  & Multinex*          & 19.76 & 0.8465 & 0.1481 & 0.1200 & 0.4231 & 44.38 & 0.4991 & 0.3870 \\
        \cline{1-1}\cline{3-11}
        \multirow{17}{*}{\rotatebox{90}{Ours}} &
        & DiffLL*             & 21.45 & 0.9093 & 0.1246 & 0.1201 & 0.5346 & 48.94 & 0.5842 & 0.4127 \\
        &  & DiffLL$\dagger$   & 21.67 & 0.9120 & 0.1117 & 0.1139 & 0.5429 & 49.81 & 0.5959 & 0.4358 \\
        &  & DReti++*      & 22.41 & 0.9246 & 0.1130 & 0.1059 & 0.6287 & 52.99 & 0.5891 & 0.4148 \\
        &  & DReti++$\dagger$ & 22.45 & 0.9257 & 0.0995 & 0.1043 & 0.6329 & 53.84 & 0.5992 & 0.4280 \\
        &  & Reti-Diff*        & 22.17 & 0.9240 & 0.1003 & 0.1102 & 0.6580 & 56.94 & 0.6259 & 0.4360 \\
        &  & Reti-Diff$\dagger$ & 22.26 & 0.9267 & 0.0865 & 0.1040 & 0.6647 & 55.44 & 0.6401 & 0.4561 \\
        &  & ReDDiT*           & 22.72 & 0.9174 & 0.0792 & 0.0987 & 0.6584 & 56.69 & 0.6295 & 0.4607 \\
        &  & ReDDiT$\dagger$   & 22.84 & 0.9193 & 0.0765 & 0.0866 & 0.6628 & 57.35 & \underline{0.6933} & 0.4738 \\
        &  & Multinex*          & 19.96 & 0.9130 & 0.1354 & 0.1170 & 0.5786 & 46.93 & 0.5558 & 0.4166 \\
        &  & Multinex$\dagger$ & 20.44 & 0.9184 & 0.1405 & 0.1183 & 0.6147 & 45.53 & 0.5861 & 0.4287 \\
        &  & Bi-Bridge*          & 23.01 & 0.9179 & 0.0914 & 0.1071 & 0.6675 & 58.92 & 0.6306 & 0.4386 \\
        &  & Bi-Bridge$\dagger$  & 23.08 & 0.9251 & 0.0845 & 0.0948 & 0.6617 & 59.83 & 0.6323 & 0.4489 \\
        &  & AutoDIR           & 23.04 & 0.9282 & 0.0930 & 0.1082 & 0.6499 & 57.32 & 0.6177 & 0.4254 \\
        &  & AutoDIR$\dagger$  & 23.14 & 0.9289 & 0.0853 & 0.0910 & 0.6564 & 58.08 & 0.6301 & 0.4380 \\
        &  & UNICE             & 23.65 & 0.9248 & 0.0820 & 0.0899 & 0.6829 & 61.26 & 0.6793 & \underline{0.5183} \\
        &  & UNICE$\dagger$    & \underline{23.70} & \underline{0.9296} & \underline{0.0758} & \underline{0.0865} & \underline{0.6925} & \underline{62.23} & 0.6728 & 0.5029 \\
        &  & Ours              & \textbf{24.01} & \textbf{0.9367} & \textbf{0.0656} & \textbf{0.0798} & \textbf{0.7094} & \textbf{62.52} & \textbf{0.6991} & \textbf{0.5276} \\
        \midrule
        \multirow{5}{*}{\rotatebox{90}{UHDLL}} & \multirow{22}{*}{\rotatebox{90}{LSRW}}
        & DiffLL              & 17.93 & 0.7483 & 0.1647 & 0.1692 & 0.4828 & 41.18 & 0.4726 & 0.3413 \\
        &  & DReti++       & 18.47 & 0.7590 & 0.1462 & 0.1490 & 0.4958 & 43.71 & 0.5044 & 0.3664 \\
        &  & Reti-Diff         & 18.94 & 0.7426 & 0.1558 & 0.1404 & 0.5161 & 44.49 & 0.4837 & 0.3675 \\
        &  & ReDDiT            & 19.01 & 0.7531 & 0.1556 & 0.1400 & 0.5174 & 45.68 & 0.4944 & 0.3675 \\
        &  & Multinex*          & 18.53 & 0.7514 & 0.1598 & 0.1513 & 0.5179 & 41.95 & 0.4618 & 0.3303 \\
        \cline{1-1}\cline{3-11}
        \multirow{17}{*}{\rotatebox{90}{Ours}} &
        & DiffLL*             & 19.79 & 0.7621 & 0.1373 & 0.1418 & 0.5313 & 46.62 & 0.5167 & 0.3715 \\
        &  & DiffLL$\dagger$   & 19.87 & 0.7648 & 0.1216 & 0.1359 & 0.5407 & 48.34 & 0.5164 & 0.3780 \\
        &  & DReti++*      & 20.01 & 0.7834 & 0.1365 & 0.1336 & 0.6278 & 50.93 & 0.6038 & 0.4172 \\
        &  & DReti++$\dagger$ & 20.12 & 0.7841 & 0.1269 & 0.1238 & 0.6379 & 51.45 & 0.6174 & 0.3820 \\
        &  & Reti-Diff*        & 20.42 & 0.7672 & 0.1327 & 0.1440 & 0.5979 & 51.23 & 0.5674 & 0.3863 \\
        &  & Reti-Diff$\dagger$ & 20.48 & 0.7894 & 0.1501 & 0.1322 & 0.6060 & 48.85 & 0.5816 & 0.3985 \\
        &  & ReDDiT*           & 20.81 & 0.7982 & 0.1385 & 0.1152 & 0.6405 & 53.83 & 0.5992 & 0.4188 \\
        &  & ReDDiT$\dagger$   & 19.61 & 0.7754 & 0.1430 & 0.1273 & 0.6340 & 49.60 & 0.5989 & 0.4059 \\
        &  & Multinex*          & 19.71 & 0.7615 & 0.1582 & 0.1374 & 0.5740 & 48.04 & 0.5540 & 0.3817 \\
        &  & Multinex$\dagger$ & 19.51 & 0.7654 & 0.1431 & 0.1304 & 0.5909 & 46.19 & 0.5659 & 0.3740 \\
        &  & Bi-Bridge*          & 20.57 & 0.7786 & 0.1416 & 0.1247 & 0.6264 & 53.69 & 0.6203 & 0.3943 \\
        &  & Bi-Bridge$\dagger$  & 20.77 & 0.7785 & 0.1313 & \underline{0.1087} & 0.6455 & 50.83 & 0.6122 & 0.4136 \\
        &  & AutoDIR           & 20.64 & 0.8038 & 0.1452 & 0.1262 & 0.6282 & 52.05 & 0.6025 & 0.4189 \\
        &  & AutoDIR$\dagger$  & 20.75 & 0.7747 & 0.1391 & 0.1220 & 0.6396 & 52.61 & 0.6127 & 0.4186 \\
        &  & UNICE             & \underline{21.37} & 0.7871 & 0.1286 & 0.1114 & \underline{0.6647} & \underline{54.30} & 0.6307 & 0.4395 \\
        &  & UNICE$\dagger$    & 21.25 & \textbf{0.8157} & \underline{0.0995} & 0.1143 & 0.6329 & 54.08 & \underline{0.6401} & \underline{0.4561} \\
        &  & Ours              & \textbf{21.81} & \underline{0.8146} & \textbf{0.0865} & \textbf{0.1040} & \textbf{0.6996} & \textbf{55.44} & \textbf{0.6708} & \textbf{0.4628} \\
        \bottomrule
    \end{tabular}}%
    }
\end{table}

\subsubsection{Results for LLIE}
Table~\ref{tab:quantitative_LLIE} shows the quantitative results for the LLIE task. The upper/lower panels show the results on the UHDLL~\cite{Li2023uhdll}/LSRW~\cite{hai2023r2rnet} dataset, where models are trained either on LSRW~\cite{hai2023r2rnet}/UHDLL~\cite{Li2023uhdll} or on our dataset.
We have several observations. First, those task-specific models, when trained on the small dataset (LSRW or UHDLL), show poor generalization performance. Second, by enlarging the size of these models and retraining them on our dataset, their generalization performance can be greatly improved. Coupling them with PiSA-SR \cite{sun2024pisasr} further improves their performance. Third, the unified models, AutoDIR, Bi-Bridge and UNICE, show better generalization capability than the task-specific models. Finally, our approach consistently achieves the best performance on most metrics, demonstrating its effectiveness.

\FloatBarrier

\begin{figure}[!htbp]
    \centering
    \begin{tabularx}{\linewidth}{@{}*{6}{>{\centering\arraybackslash}X}@{}}
        Input & ReDDiT* & UNICE & UNICE$\dagger$ & Ours & GT
    \end{tabularx}\par\smallskip
    \includegraphics[width=\linewidth]{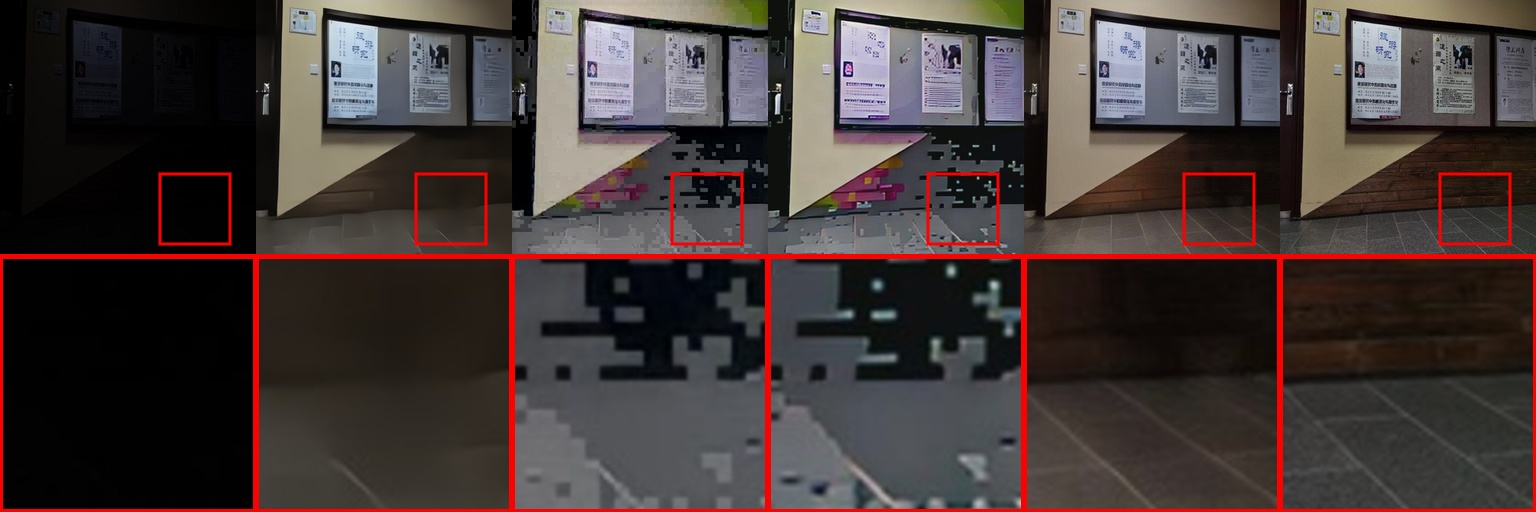}\par\smallskip
    \includegraphics[width=\linewidth]{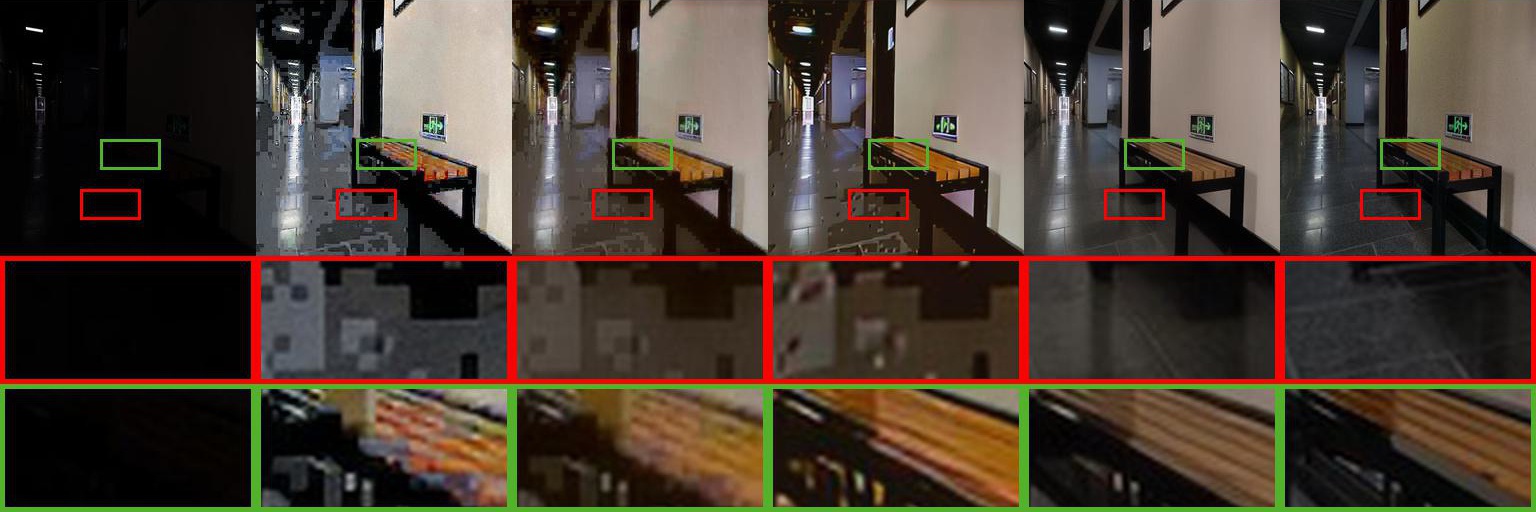}
    \includegraphics[width=\linewidth]{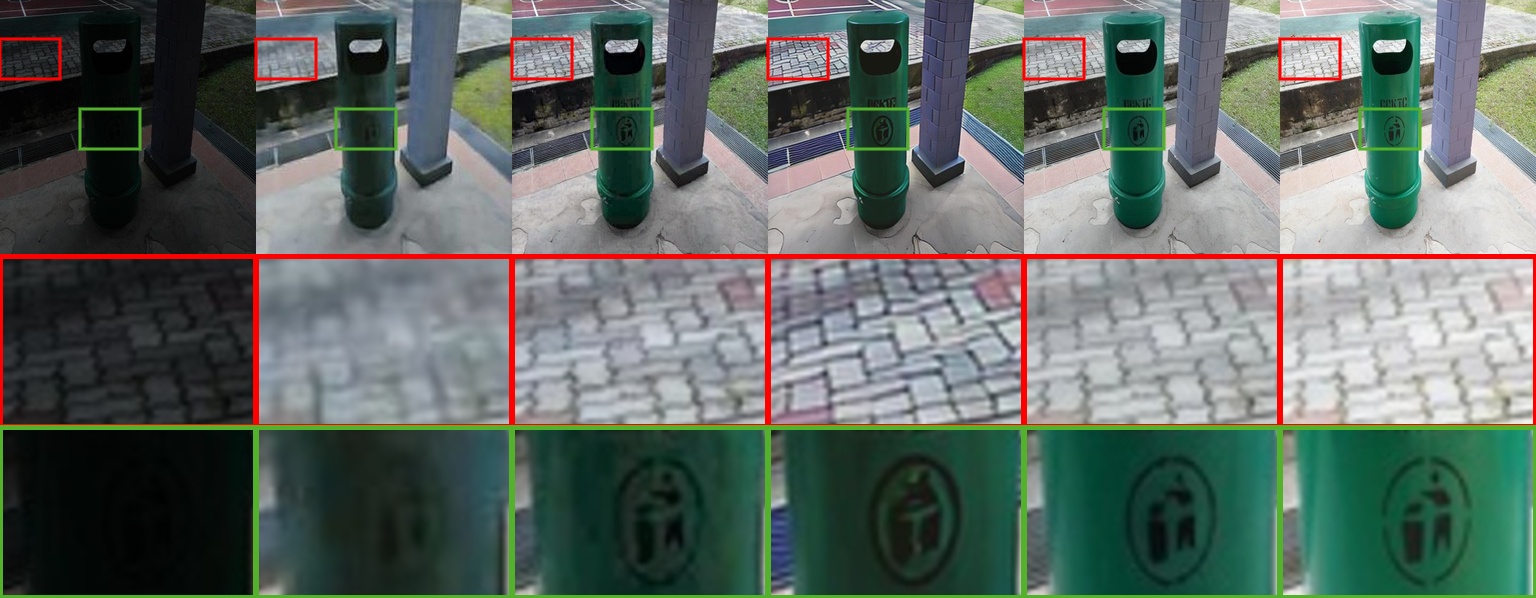}
    \caption{Qualitative comparison of different methods. The top two rows are from the LSRW dataset and the bottom row is from UHDLL. Enlarged local regions are highlighted with red and green boxes for better visualization.}
    \label{fig:qualitative}
\end{figure}

Fig.~\ref{fig:qualitative} provides qualitative comparisons for the LLIE task.
In the first two examples (from the LSRW dataset), both ReDDiT~\cite{Lan2025ReDDiT} and UNICE~\cite{ruodai2025UNICE} improve overall visibility but simultaneously amplify JPEG compression artifacts, producing severe blocky patterns on the floor (see red boxes). UNICE$\dagger$, incorporating an image restoration model~\cite{sun2024pisasr}, partially recovers structural details in the second example (as highlighted in the green box), but it can introduce additional artifacts (as shown in the red box). In the third example (from UHDLL), ReDDiT and UNICE produce inferior visibility to our GICE, and they lack clarity. UNICE$\dagger$ produces results that are inconsistent with the GT due to the hallucinations from the PiSA-SR module. The shape of the floor tile gaps, originally wavy, is straightened (see red box), and the structure of the logo on the trash bin is distorted (see green box). In contrast, the results produced by our GICE model are not only rich in details but also highly consistent with the GT. Additional visual comparisons are provided in \textbf{Appendix~\ref{appendix:experiment}}.

\begin{table}[!htbp]
    \centering
    \caption{Quantitative comparisons on SICE for the EC task. Tr. denotes the training dataset. LPI (\textit{resp.} DIS, ARN, MUS, CIQA, MAN) denotes LPIPS (\textit{resp.} DISTS, ARNIQA, MUSIQ, CLIP-IQA+, MANIQA). Symbols $\uparrow$ and $\downarrow$ indicate that a higher or lower value is better. \textbf{Bold} and \underline{Underlined} numbers indicate the best and second-best results among all methods evaluated on the same test set, including both training settings. Symbols ``*'' and ``$\dagger$'' mark larger variants and those variants coupled with PiSA-SR~\cite{sun2024pisasr}.}
    \label{tab:quantitative_EC}
    {\setlength{\tabcolsep}{5.2pt}\resizebox{\linewidth}{!}{%
    \begin{tabular}{l|lcccccccc}
        \toprule
        Tr. & Method & PSNR $\uparrow$ & SSIM $\uparrow$ & LPI. $\downarrow$ & DIS. $\downarrow$ & ARN. $\uparrow$ & MUS. $\uparrow$ & CIQA. $\uparrow$ & MAN. $\uparrow$ \\
        \midrule
        \multirow{10}{*}{\rotatebox{90}{SICE}}
        & LCDPNet                    & 14.64 & 0.6501 & 0.2636 & 0.2048 & 0.6273 & 43.41 & 0.5441 & 0.3288 \\
        & LCDPNet$\dagger$           & 14.64 & 0.6707 & 0.2675 & 0.2024 & 0.6286 & 43.35 & 0.5878 & 0.3390 \\
        & FECNet                     & 14.86 & 0.6607 & 0.2692 & 0.1913 & 0.6232 & 43.30 & 0.5551 & 0.3345 \\
        & FECNet$\dagger$            & 15.05 & 0.6675 & 0.2360 & 0.2077 & 0.6267 & 43.35 & 0.5770 & 0.3357 \\
        & CoTF                       & 15.43 & 0.6557 & 0.2436 & 0.1832 & 0.6218 & 43.84 & 0.6006 & 0.3256 \\
        & CoTF$\dagger$              & 15.69 & 0.7086 & 0.2665 & 0.1855 & 0.6359 & 43.43 & 0.5957 & 0.3475 \\
        & CSEC                       & 15.91 & 0.6879 & 0.2432 & 0.1861 & 0.6263 & 43.36 & 0.5776 & 0.3359 \\
        & CSEC$\dagger$              & 16.17 & 0.6914 & 0.2245 & 0.1890 & 0.6333 & 43.94 & 0.5871 & 0.3417 \\
        & Ex-Slot                    & 16.01 & 0.6968 & 0.2337 & 0.1845 & 0.6394 & 43.24 & 0.5843 & 0.3433 \\
        & Ex-Slot$\dagger$           & 16.29 & 0.7125 & 0.2202 & 0.1762 & 0.6473 & 44.29 & 0.6105 & 0.3464 \\
        \cline{1-1}\cline{2-10}
        \multirow{17}{*}{\rotatebox{90}{Ours}}
        & LCDPNet*                   & 18.83 & 0.8201 & 0.2068 & 0.1356 & 0.6743 & 48.44 & 0.6443 & 0.2969 \\
        & LCDPNet$\dagger$           & 18.86 & 0.8154 & 0.1932 & 0.1354 & 0.6880 & 49.38 & 0.6654 & 0.3220 \\
        & FECNet*                    & 18.87 & 0.8207 & 0.1876 & 0.1378 & 0.6606 & 48.08 & 0.6474 & 0.3154 \\
        & FECNet$\dagger$            & 18.94 & 0.8331 & 0.1792 & 0.1374 & 0.6627 & 47.57 & 0.6317 & 0.3236 \\
        & CSEC*                      & 19.35 & 0.8253 & 0.1742 & 0.1351 & 0.6826 & 49.35 & 0.6631 & 0.3261 \\
        & CSEC$\dagger$              & 19.54 & 0.7998 & 0.1701 & 0.1990 & 0.6490 & 39.56 & 0.5405 & 0.3333 \\
        & CoTF*                      & 19.59 & 0.8272 & 0.1632 & 0.1448 & 0.6895 & 48.86 & 0.6428 & 0.3309 \\
        & CoTF$\dagger$              & 19.75 & 0.8411 & 0.1548 & 0.1486 & 0.6659 & 44.05 & 0.6139 & 0.3592 \\
        & Bi-Bridge*                   & 20.25 & 0.8363 & 0.1503 & 0.1505 & 0.6534 & 47.33 & 0.5998 & 0.3643 \\
        & Bi-Bridge$\dagger$           & 20.49 & 0.8318 & 0.1495 & 0.1849 & 0.6549 & 42.16 & 0.5684 & 0.3730 \\
        & AutoDIR*                   & 20.67 & 0.8261 & 0.1486 & 0.1871 & 0.6581 & 41.94 & 0.5760 & 0.3833 \\
        & AutoDIR$\dagger$           & 20.73 & 0.8573 & 0.1484 & 0.1481 & 0.6798 & 45.28 & 0.6272 & 0.3844 \\
        & Ex-Slot*                   & 20.78 & 0.8435 & 0.1463 & 0.1666 & 0.6713 & 44.75 & 0.5993 & 0.3866 \\
        & Ex-Slot$\dagger$           & 21.13 & 0.8501 & 0.1444 & 0.1600 & 0.6539 & 44.11 & 0.5835 & 0.3885 \\
        & UNICE                      & 21.26 & 0.8678 & 0.1421 & 0.1388 & \underline{0.6977} & \underline{49.39} & \underline{0.6855} & 0.3962 \\
        & UNICE$\dagger$             & \underline{21.40} & \underline{0.8704} & \underline{0.1389} & \underline{0.1316} & 0.6657 & 48.46 & 0.6345 & \underline{0.3976} \\
        & Ours                       & \textbf{21.80} & \textbf{0.8801} & \textbf{0.1325} & \textbf{0.1305} & \textbf{0.6986} & \textbf{49.85} & \textbf{0.6910} & \textbf{0.4016} \\
        \bottomrule
    \end{tabular}}%
    }
\end{table}

\subsubsection{Results for EC}
Exposure correction requires handling both under-exposed and over-exposed regions, providing a complementary evaluation to LLIE. We evaluate on SICE~\cite{cai2018sice} using the EC-specific and unified baselines introduced in Sec.~\ref{sec:experimental_setup}. To avoid overlap between training and testing sequences, we split SICE at the multi-exposure sequence (MES) level, using 90\% of the MES for training and the remaining 10\% for testing. Table~\ref{tab:quantitative_EC} distinguishes two training settings: the upper panel reports SICE-trained baselines as an in-domain reference, whereas the lower panel reports models trained on our constructed dataset and evaluated on the same SICE test split.

Training on our dataset substantially improves the performance of the competing methods, highlighting the importance of training-data scale and diversity. Under this shared training setting, GICE achieves the best results across all eight metrics, including a PSNR of 21.80~dB, an LPIPS of 0.1325, and a MUSIQ of 49.85. These results indicate that its improvements in pixel-level fidelity are accompanied by gains in perceptual quality rather than brightness correction alone.

\clearpage

\begin{figure}[!htbp]
    \centering
    \begin{tabularx}{\linewidth}{@{}*{6}{>{\centering\arraybackslash}X}@{}}
        Input & Ex-Slot & UNICE & UNICE$\dagger$ & Ours & GT
    \end{tabularx}\par\smallskip
    \includegraphics[width=\linewidth]{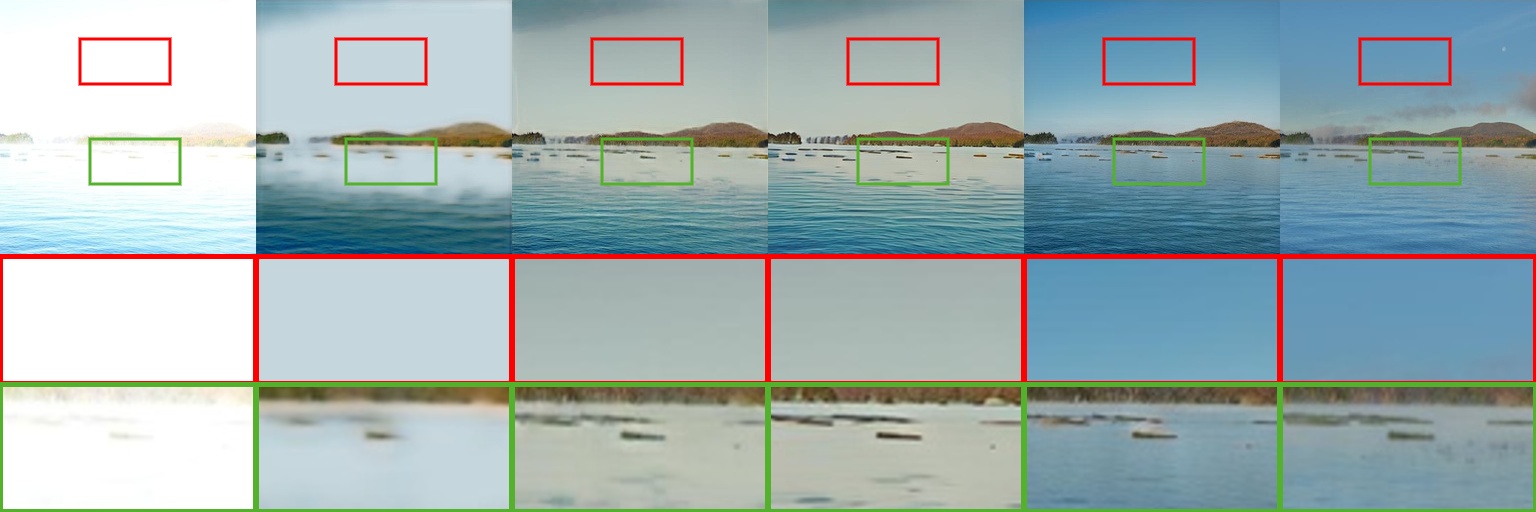}\par\smallskip
    \includegraphics[width=\linewidth]{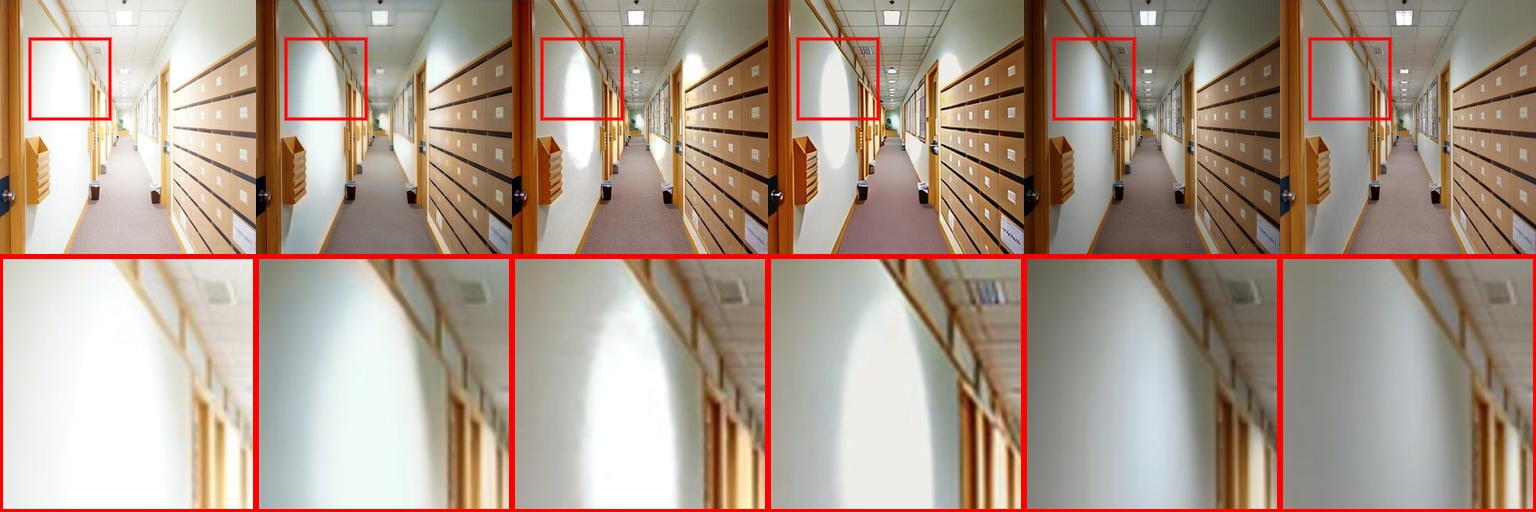}
    \includegraphics[width=\linewidth]{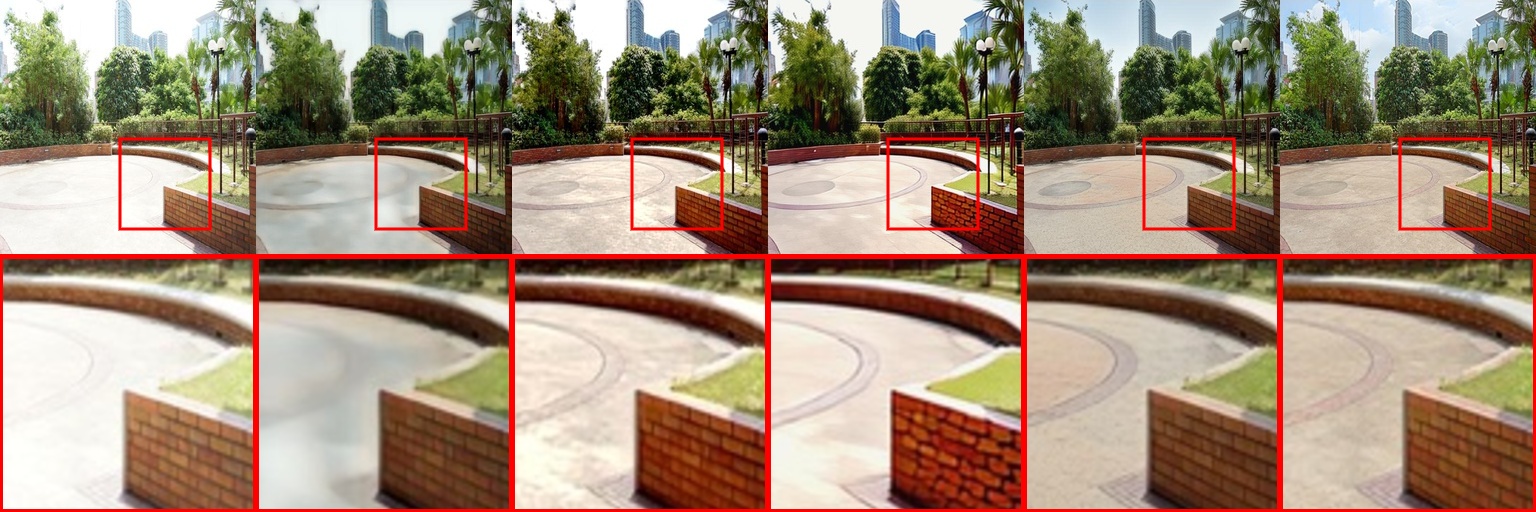}
    \caption{Qualitative comparisons on SICE for the EC task. All methods are trained on our constructed dataset. The examples cover severe overexposure, localized overexposure, and low-light conditions. Red and green boxes indicate enlarged local regions.}
    \label{fig:qualitative_EC}
\end{figure}

Fig.~\ref{fig:qualitative_EC} complements these quantitative results with examples spanning severe overexposure, localized overexposure, and low-light conditions. Compared with methods that mainly adjust brightness and contrast, GICE produces more detailed reconstructions in over-exposed regions and improves visibility in dark regions while preserving scene structures. For severely saturated inputs, however, plausible reconstructed textures should not be interpreted as exact recovery of unobserved content. \textbf{Appendix~\ref{appendix:hallucination}} provides a more detailed visual analysis of diffusion-prior hallucination in severely saturated regions. Additional comparisons with SICE-trained baselines are provided in \textbf{Appendix~\ref{appendix:experiment}}.

\clearpage

\begin{table}[!htbp]
    \centering
    \caption{Quantitative comparisons on the BIE task. Tr./Te. denote the training/testing datasets. LPI (\textit{resp.} DIS, ARN, MUS, CIQA, MAN) denotes LPIPS (\textit{resp.} DISTS, ARNIQA, MUSIQ, CLIP-IQA+, MANIQA). Symbols $\uparrow$ and $\downarrow$ indicate that a higher or lower value is better. \textbf{Bold} and \underline{Underlined} numbers indicate the best and second-best results among all methods evaluated on the same test set, including both training settings. Symbols ``*'' and ``$\dagger$'' mark larger variants and those variants coupled with PiSA-SR~\cite{sun2024pisasr}. For Backlit dataset, FR-IQA metrics are unavailable due to the lack of ground-truth and are reported as ``--''.}
    \label{tab:quantitative_BIE}
    {\renewcommand{\arraystretch}{0.94}
    \setlength{\tabcolsep}{5.2pt}\resizebox{\linewidth}{!}{%
    \begin{tabular}{l|l|lcccccccc}
        \toprule
        Tr. & Te. & Method & PSNR $\uparrow$ & SSIM $\uparrow$ & LPI. $\downarrow$ & DIS. $\downarrow$ & ARN. $\uparrow$ & MUS. $\uparrow$ & CIQA. $\uparrow$ & MAN. $\uparrow$ \\
        \midrule
        \multirow{5}{*}{\rotatebox{90}{BAID}} & \multirow{22}{*}{\rotatebox{90}{BAID}}
        & CLIP-LIT       & 22.42 & 0.9365 & 0.0889 & 0.1092 & 0.6791 & 47.37 & 0.5429 & 0.3370 \\
        & & RAVE         & 22.56 & 0.9325 & 0.0820 & 0.0997 & 0.6765 & 48.73 & 0.5471 & 0.3869 \\
        & & DReti++      & 23.13 & 0.9427 & 0.0880 & 0.0996 & 0.6704 & 47.80 & 0.5553 & 0.3445 \\
        & & Reti-Diff    & \underline{24.32} & \underline{0.9556} & \underline{0.0762} & \underline{0.0737} & 0.6839 & 49.55 & 0.5650 & 0.4009 \\
        & & ReDDiT       & \textbf{25.32} & \textbf{0.9639} & \textbf{0.0735} & \textbf{0.0649} & 0.6903 & 49.13 & 0.5762 & 0.3890 \\
        \cline{1-1}\cline{3-11}
        \multirow{17}{*}{\rotatebox{90}{Ours}} &
        & CLIP-LIT*          & 18.64 & 0.8619 & 0.1096 & 0.1114 & 0.6879 & 50.84 & 0.5920 & 0.4138 \\
        & & CLIP-LIT$\dagger$  & 18.70 & 0.8719 & 0.1032 & 0.1148 & 0.6838 & 51.36 & 0.6016 & 0.4188 \\
        & & RAVE*              & 18.71 & 0.8781 & 0.1024 & 0.1176 & 0.6859 & 51.64 & 0.6072 & 0.4176 \\
        & & RAVE$\dagger$      & 18.83 & 0.8766 & 0.0998 & 0.1002 & 0.6907 & 50.13 & 0.5956 & 0.4211 \\
        & & DReti++*       & 19.01 & 0.8881 & 0.0825 & 0.1002 & 0.6943 & 50.21 & 0.6045 & 0.4375 \\
        & & DReti++$\dagger$ & 19.08 & 0.8977 & 0.0892 & 0.1025 & 0.6962 & 50.24 & 0.6013 & 0.4378 \\
        & & Reti-Diff*         & 19.11 & 0.8981 & 0.0935 & 0.1052 & 0.6817 & 51.48 & 0.6043 & 0.4335 \\
        & & Reti-Diff$\dagger$ & 19.15 & 0.8914 & 0.0904 & 0.1055 & 0.6885 & 51.36 & 0.6166 & 0.4315 \\
        & & ReDDiT*            & 19.20 & 0.9048 & 0.0952 & 0.1095 & 0.6802 & 51.27 & 0.6145 & 0.4324 \\
        & & ReDDiT$\dagger$    & 19.31 & 0.8868 & 0.0906 & 0.1049 & 0.6881 & 52.90 & 0.6166 & 0.4369 \\
        & & Bi-Bridge*  & 19.44 & 0.9009 & 0.0902 & 0.1059 & 0.6906 & 51.15 & 0.6072 & 0.4375 \\
        & & Bi-Bridge$\dagger$   & 19.26 & 0.9066 & 0.0862 & 0.1037 & 0.6925 & 50.73 & 0.6096 & 0.4436 \\
        & & AutoDIR  & 19.46 & 0.8898 & 0.0865 & 0.0974 & 0.6940 & 52.06 & 0.6128 & 0.4451 \\
        & & AutoDIR$\dagger$   & 19.67 & 0.9110 & 0.0846 & 0.0998 & 0.6935 & 51.14 & 0.6125 & \underline{0.4588} \\
        & & UNICE              & 19.80 & 0.9018 & 0.0853 & 0.0984 & \underline{0.6971} & 52.20 & 0.6181 & 0.4526 \\
        & & UNICE$\dagger$     & 19.86 & 0.8965 & 0.0873 & 0.0977 & 0.6961 & \underline{53.49} & \underline{0.6254} & 0.4470 \\
        & & Ours               & 20.22 & 0.9044 & 0.0765 & 0.0861 & \textbf{0.6973} & \textbf{53.85} & \textbf{0.6398} & \textbf{0.4620} \\
        \midrule
        \multirow{5}{*}{\rotatebox{90}{BAID}} & \multirow{22}{*}{\rotatebox{90}{Backlit}}
        & CLIP-LIT     & -- & -- & -- & -- & 0.6418 & 42.93 & 0.5390 & 0.2822 \\
        & & RAVE        & -- & -- & -- & -- & 0.6431 & 43.34 & 0.5428 & 0.3051 \\
        & & DReti++ & -- & -- & -- & -- & 0.6520 & 44.93 & 0.5512 & 0.3330 \\
        & & Reti-Diff   & -- & -- & -- & -- & 0.6561 & 43.60 & 0.5694 & 0.3510 \\
        & & ReDDiT      & -- & -- & -- & -- & 0.6580 & 44.54 & 0.5634 & 0.3674 \\
        \cline{1-1}\cline{3-11}
        \multirow{17}{*}{\rotatebox{90}{Ours}} &
        & CLIP-LIT*            & -- & -- & -- & -- & 0.6443 & 52.21 & 0.6441 & 0.4122 \\
        & & CLIP-LIT$\dagger$    & -- & -- & -- & -- & 0.6445 & 52.99 & 0.6538 & 0.4120 \\
        & & RAVE*                 & -- & -- & -- & -- & 0.6495 & 52.99 & 0.6366 & 0.3887 \\
        & & RAVE$\dagger$        & -- & -- & -- & -- & 0.6495 & 52.96 & 0.6454 & 0.3805 \\
        & & DReti++*         & -- & -- & -- & -- & 0.6535 & 52.01 & 0.6380 & 0.3671 \\
        & & DReti++$\dagger$ & -- & -- & -- & -- & 0.6547 & 52.50 & 0.6354 & 0.3621 \\
        & & Reti-Diff*           & -- & -- & -- & -- & 0.6552 & 49.61 & 0.6600 & 0.4195 \\
        & & Reti-Diff$\dagger$   & -- & -- & -- & -- & 0.6557 & 49.43 & 0.6603 & 0.4199 \\
        & & ReDDiT*              & -- & -- & -- & -- & 0.6565 & 52.31 & 0.6381 & 0.3501 \\
        & & ReDDiT$\dagger$      & -- & -- & -- & -- & 0.6573 & 49.43 & 0.6521 & 0.4151 \\
        & & Bi-Bridge*             & -- & -- & -- & -- & 0.6548 & 49.02 & 0.6670 & 0.4240 \\
        & & Bi-Bridge$\dagger$     & -- & -- & -- & -- & 0.6611 & 51.83 & 0.6396 & 0.3416 \\
        & & AutoDIR              & -- & -- & -- & -- & 0.6639 & 46.61 & 0.6641 & \underline{0.4286} \\
        & & AutoDIR$\dagger$     & -- & -- & -- & -- & \underline{0.6652} & 47.83 & 0.6555 & 0.3946 \\
        & & UNICE                & -- & -- & -- & -- & 0.6630 & \underline{53.30} & 0.6508 & 0.4109 \\
        & & UNICE$\dagger$       & -- & -- & -- & -- & 0.6640 & 53.25 &  \underline{0.6674} & \underline{0.4286} \\
        & & Ours                 & -- & -- & -- & -- & \textbf{0.6712} & \textbf{54.13} & \textbf{0.6854} & \textbf{0.4483} \\
        \bottomrule
    \end{tabular}}%
    }
\end{table}

\clearpage

\subsubsection{Results for BIE}
Backlit scenes combine dark foregrounds with bright backgrounds, requiring spatially balanced enhancement rather than a uniform exposure adjustment. We evaluate on BAID~\cite{lv2022backlitnet}, which provides ground truth, and Backlit~\cite{liang2023CLIP-LIT}, which does not. In addition to the BIE-specific methods RAVE~\cite{Gaintseva2024RAVE} and CLIP-LIT~\cite{liang2023CLIP-LIT}, we include adapted LLIE methods and unified enhancement models. For CLIP-LIT, we use the improved implementation provided in~\cite{Gaintseva2024RAVE}. Table~\ref{tab:quantitative_BIE} reports BAID-trained baselines as a reference and compares models trained on our dataset on both evaluation datasets. Only no-reference metrics are reported on Backlit because ground truth is unavailable.

The results reveal a distinction between in-domain fidelity and cross-domain perceptual quality. BAID-trained baselines obtain higher full-reference scores on BAID, but their no-reference scores decrease when evaluated on Backlit. Among models trained on our dataset, GICE achieves the highest PSNR and the lowest LPIPS and DISTS on BAID. It also achieves the best scores on all four no-reference metrics on both BAID and Backlit. Thus, its advantage is not restricted to matching the appearance of a single paired benchmark but extends to perceptual enhancement under a different backlit-image distribution.

\begin{figure}[!htbp]
    \centering
    \begin{tabularx}{0.93\linewidth}{@{}*{6}{>{\centering\arraybackslash}X}@{}}
        Input & RAVE* & UNICE & UNICE$\dagger$ & Ours & GT
    \end{tabularx}\par\smallskip
    \includegraphics[width=0.93\linewidth]{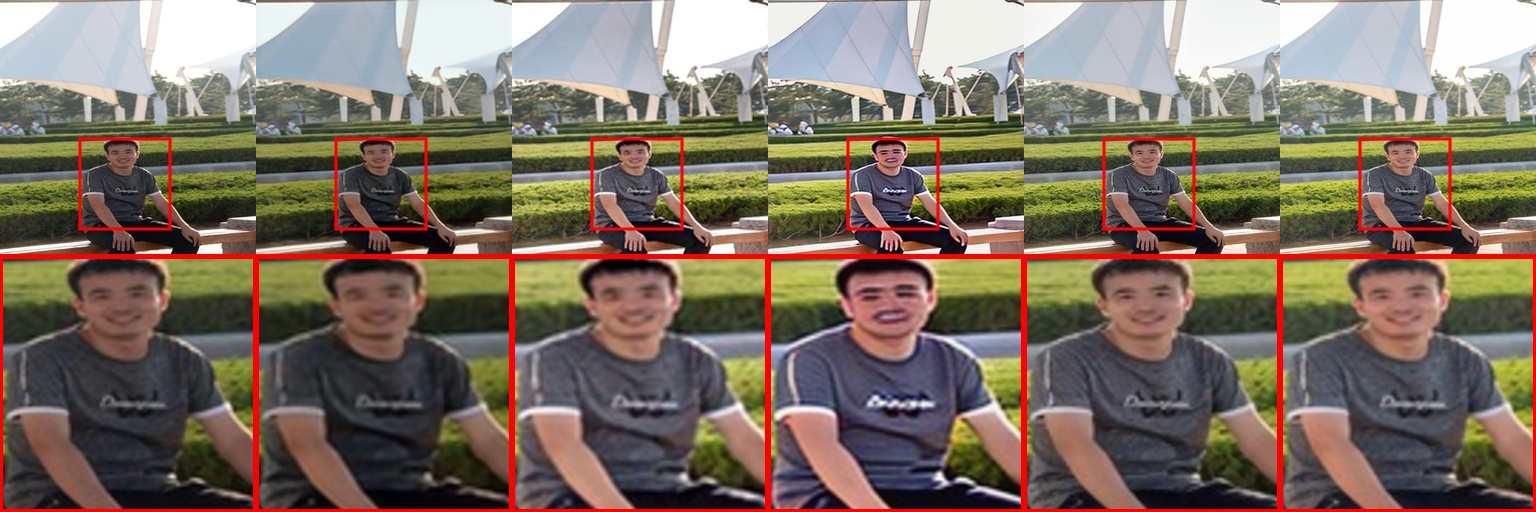}\par\smallskip
    \includegraphics[width=0.93\linewidth]{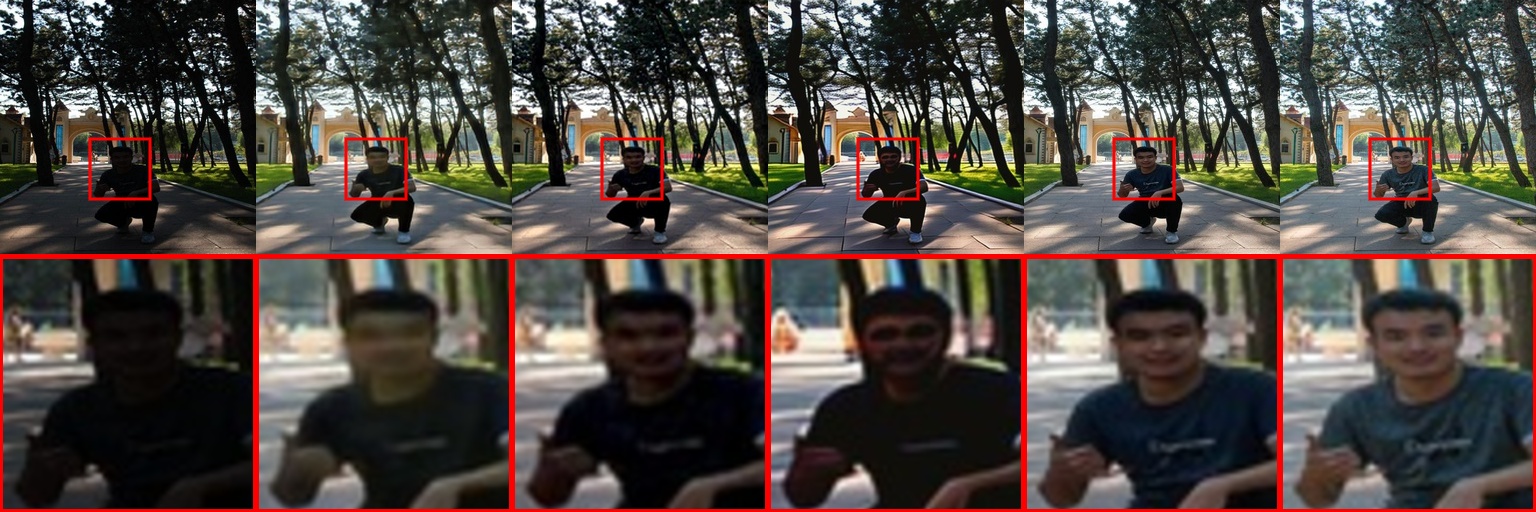}
    \includegraphics[width=0.93\linewidth]{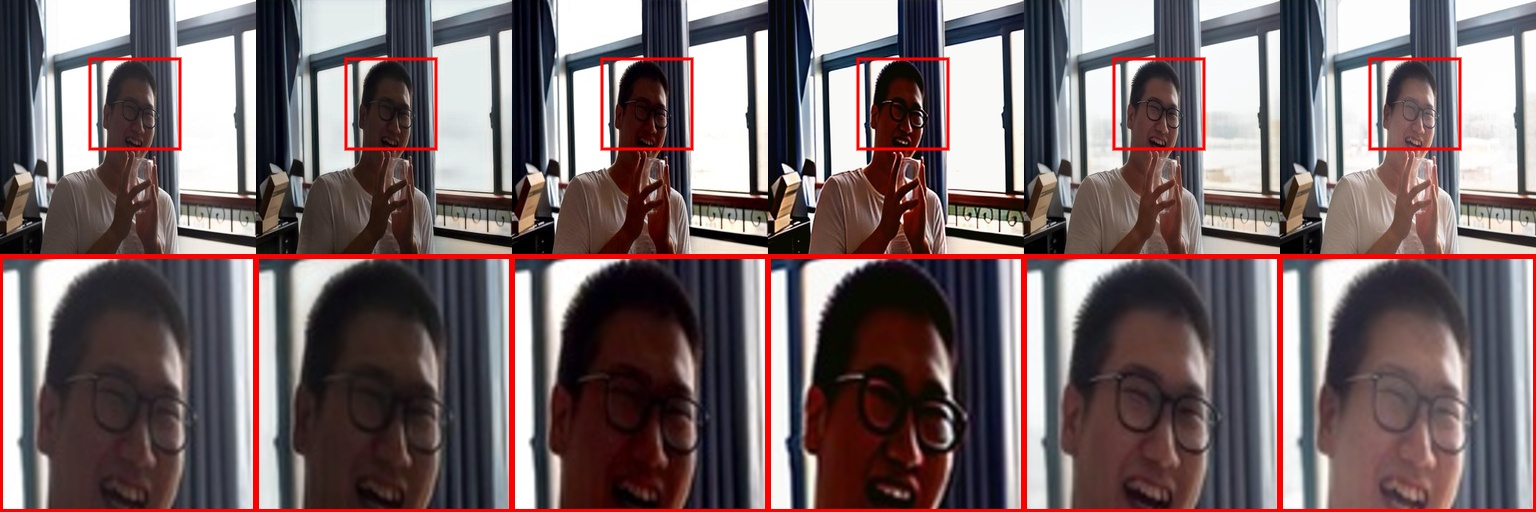}
    \caption{Qualitative comparisons on BAID~\cite{lv2022backlitnet} for the BIE task. All methods are trained on our constructed dataset. The ground truth is included for reference, and red and green boxes indicate enlarged local regions.}
    \label{fig:qualitative_BAID}
\end{figure}

Fig.~\ref{fig:qualitative_BAID} provides qualitative comparisons on BAID, with ground truth included to assess contrast correction and structural fidelity together. These examples complement the quantitative evaluation by allowing direct comparison of foreground visibility, bright-region appearance, and local detail preservation. Further visual comparisons on the unpaired Backlit dataset remain in \textbf{Appendix~\ref{appendix:experiment}}.

\FloatBarrier

\begin{table}[!htbp]
\centering
\caption{Ablation study on the variants of GICE.}
\label{tab:ablation}
\small
\begin{tabular}{lcccc}
\toprule
Variant & PSNR $\uparrow$ & SSIM $\uparrow$ & MUSIQ $\uparrow$ & MANIQA $\uparrow$ \\
\midrule
w/o Triplet Supervision & 20.72 & 0.7892 & 51.59 & 0.4463 \\
w/o Adaptive Decomposition & 19.84 & 0.7706 & 50.86 & 0.4274 \\
w/o Skip Convolution & 21.28 & 0.8011 & 53.08 & 0.4539 \\
w/o Learnable Prompts & 21.35 & 0.8030 & 53.12 & 0.4551 \\
w/o Degradation Simulation & 20.36 & 0.7737 & 51.24 & 0.4382 \\
w/o Diffusion Prior & 20.78 & 0.7698 & 49.60 & 0.4180 \\
w/o Multi-layer Injection & 21.39 & 0.8042 & 53.71 & 0.4546 \\
w/o Multi-layer Adaptive Weights & 21.55 & 0.8087 & 54.26 & 0.4573 \\
w/o $E$ & 21.08 & 0.7951 & 52.96 & 0.4487 \\
w/o $C$ & 20.69 & 0.7879 & 52.10 & 0.4421 \\
\midrule
Full model & \textbf{21.81} & \textbf{0.8146} & \textbf{55.44} & \textbf{0.4628} \\
\bottomrule
\end{tabular}%
\end{table}

\subsection{Ablation Study}
\label{sec:ablation}

Having established the cross-task performance of GICE, we next isolate the contributions of its main design choices. We evaluate ten controlled variants: (1) w/o Triplet Supervision, where we replace triplet training \((I_i, I_j, I_{\text{gt}})\) with paired training \((I_i, I_{\text{gt}})\); (2) w/o Adaptive Decomposition, where we remove the adaptive decomposition and directly feed the input image into the diffusion model; (3) w/o Skip Convolution, where we remove the residual skip-convolution pathway; (4) w/o Learnable Prompts, where the learnable prompt embeddings are disabled; (5) w/o Degradation Simulation, where we remove the proposed degradation synthesis for constructing structurally degraded inputs; (6) w/o Diffusion Prior, where we do not load pretrained diffusion weights and train the backbone from scratch; (7) w/o Multi-layer Injection, where multi-layer feature injection is disabled; (8) w/o Multi-layer Adaptive Weights, where the adaptive weights for multi-layer feature injection are removed; (9) w/o \(E\), where the \(E\) module is removed; and (10) w/o \(C\), where the \(C\) module is removed.

All variants are trained under the same settings as the full model and evaluated on LSRW, consistent with the evaluation protocol above. The results are summarized in Table~\ref{tab:ablation}. Removing any component degrades performance, but the magnitude of the drop reveals complementary roles. In particular, removing adaptive decomposition causes the largest PSNR reduction (21.81 to 19.84 dB), while training without the pretrained diffusion prior produces the lowest MUSIQ and MANIQA scores (49.60 and 0.4180). Removing either $E$ or $C$ also consistently hurts all four metrics, supporting the proposed decomposition into exposure-variant and exposure-invariant information. Finally, disabling multi-layer injection or its adaptive weights yields smaller but consistent losses, indicating that layer-specific conditioning further improves the use of the two complementary components. \textbf{Appendix~\ref{appendix:complexity}} further compares the computational complexity of GICE with competing diffusion-based methods.

\begin{figure}[!htbp]
    \centering
    \begin{minipage}[t]{0.49\linewidth}
        \centering\footnotesize
        \setlength{\tabcolsep}{2pt}
        \begin{tabularx}{\linewidth}{@{}*{3}{>{\centering\arraybackslash}X}@{}}
            Input $I$ & Exposure-variant component $E$ & Exposure-invariant residual $C$
        \end{tabularx}\par\smallskip
        \includegraphics[width=\linewidth]{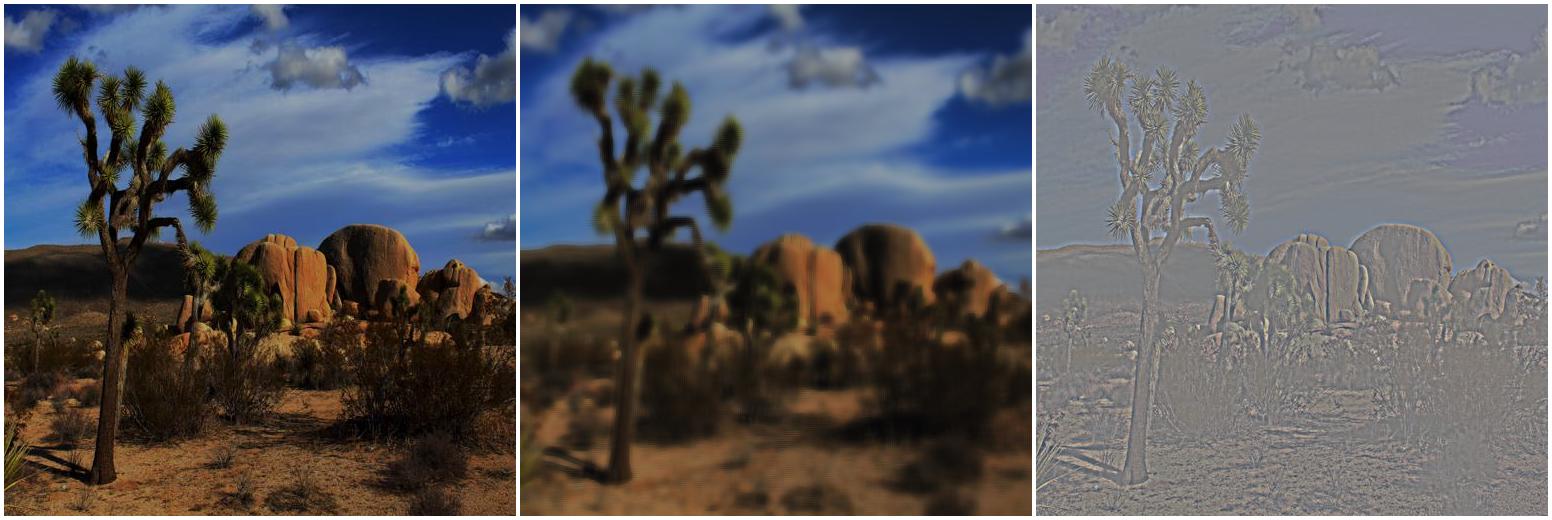}
    \end{minipage}\hfill
    \begin{minipage}[t]{0.49\linewidth}
        \centering\footnotesize
        \setlength{\tabcolsep}{2pt}
        \begin{tabularx}{\linewidth}{@{}*{3}{>{\centering\arraybackslash}X}@{}}
            Input $I$ & Exposure-variant component $E$ & Exposure-invariant residual $C$
        \end{tabularx}\par\smallskip
        \includegraphics[width=\linewidth]{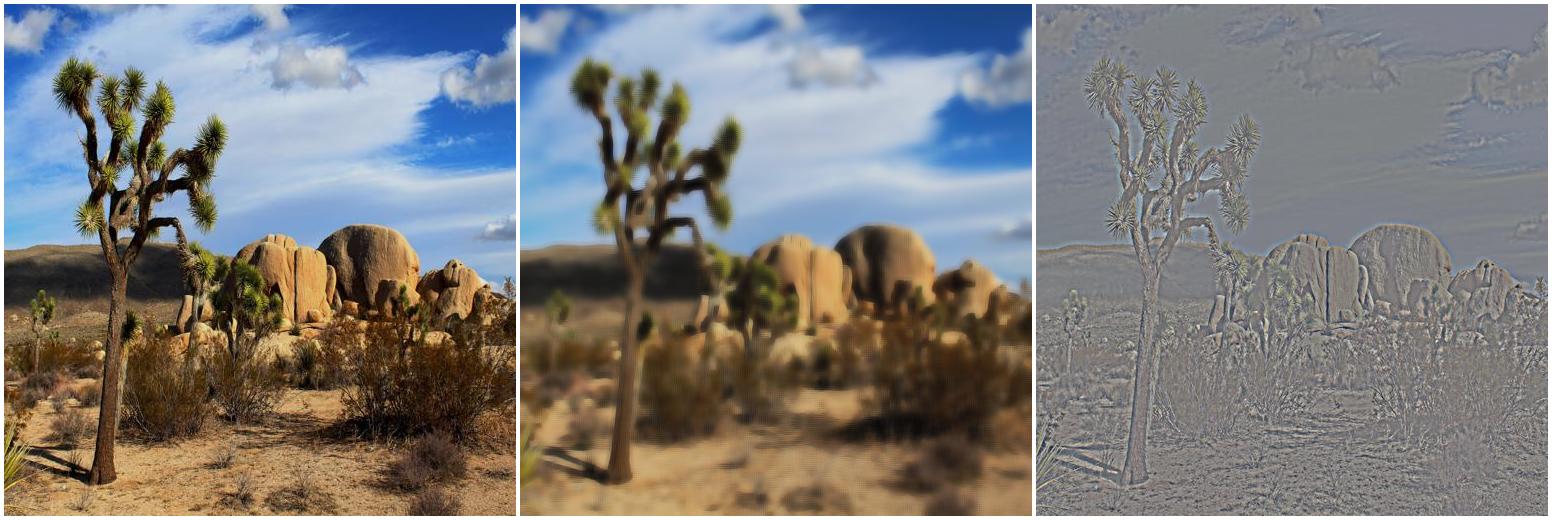}
    \end{minipage}
    \caption{Visualization of the exposure-aware decomposition for two observations of the same scene captured at different exposure levels.}
    \label{fig:decomp_sice}
\end{figure}

\FloatBarrier

\subsection{Visualization of Decomposition Results}
\label{sec:decomposition_results}
Fig.~\ref{fig:decomp_sice} visualizes the learned decomposition of two differently exposed observations. The exposure-variant component $E$ retains color and coarse spatial layout while suppressing high-frequency details under the smoothness constraint in Eq.~\eqref{eq:smooth_loss}. Its appearance varies with input brightness, confirming its sensitivity to exposure-dependent intensity and contrast.

In contrast, the exposure-invariant residual $C$ emphasizes object boundaries and fine structures, such as branches, rocks, shrubs, and cloud edges. These structures remain spatially consistent across exposures, as encouraged by Eq.~\eqref{eq:con_loss}. The results demonstrate a complementary separation: $E$ captures large-scale appearance variations, whereas $C$ preserves exposure-stable geometry and textures. This supports the layer-adaptive conditioning in Sec.~\ref{sec:diffusion}, which uses $E$ for contrast correction and $C$ for structure preservation.

\section{Conclusion}
We presented GICE, a unified and generalized framework for image contrast enhancement, to robustly handle multiple types of contrast degradation within a single model. By integrating exposure-aware decomposition with diffusion priors, our model effectively separates exposure-variant appearance from exposure-stable scene content and leverages generative priors for high-fidelity detail restoration. The proposed layer-adaptive conditioning mechanism further balances global contrast correction and local structure preservation across diffusion layers. Extensive experiments across low-light enhancement, backlit enhancement, and exposure correction tasks demonstrated that GICE achieved superior perceptual quality, structural fidelity, and generalization performance compared with state-of-the-art task-specific and unified models.

While effective, GICE has some limitations. First, it takes SD-Turbo as the backbone and employs a one-step diffusion strategy for efficiency, which sacrifices a little visual quality. Second, the model size of GICE can be further reduced by pruning and quantization techniques. In addition, broader downstream enhancement tasks can be explored in the future.

\clearpage
\appendix
\setcounter{figure}{0}
\setcounter{table}{0}
\setcounter{equation}{0}
\renewcommand{\thefigure}{S\arabic{figure}}
\renewcommand{\thetable}{S\arabic{table}}
\renewcommand{\theequation}{S\arabic{equation}}
\renewcommand{\theHfigure}{supp.\arabic{figure}}
\renewcommand{\theHtable}{supp.\arabic{table}}
\renewcommand{\theHequation}{supp.\arabic{equation}}
\titleformat{\section}
  {\normalfont\fontsize{16pt}{19pt}\selectfont\bfseries\color{vclabink}}
  {\textcolor{polyured}{\rule[-.06em]{0.26em}{1.05em}}\hspace{0.5em}Appendix~\thesection}{0.55em}{}

\section{Training Data Construction}
\label{appendix:data}
\begin{figure}[!htbp]
    \centering
    \includegraphics[width=0.91\linewidth]{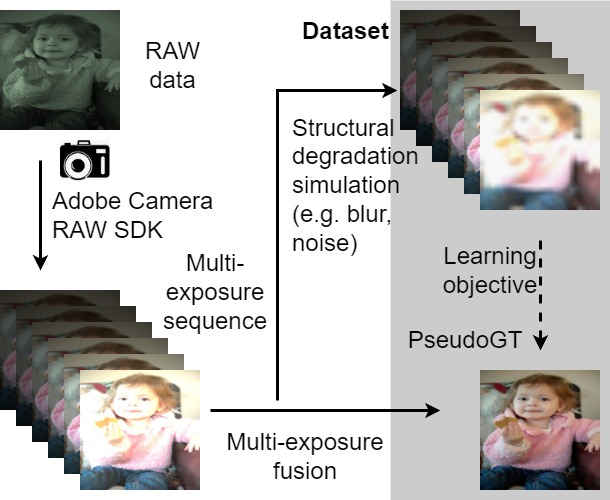}
    \caption{Illustration of our training data construction pipeline.}
    \label{fig:data_gen}
\end{figure}

Based on previous works~\cite{ruodai2025UNICE,ruodai2024uec,afifi2021msec}, we build a pipeline to construct our training data, as illustrated in Fig. \ref{fig:data_gen}. We first collect high-bit RAW images from publicly available datasets, including AODRAW~\cite{li2024AODRaw}, FiveK~\cite{bychkovsky2011fivek}, HDRP~\cite{hasinoff2016HDRP}, PASCAL-RAW~\cite{omid2014pascalraw}, PPR10K~\cite{jie2021PPR10K}, RAISE~\cite{dang2015raise}, and RAW-NOD~\cite{morawski2022RAWNOD}. We then process each RAW image using the Adobe Camera RAW SDK, where the exposure value (EV) is adjusted to \(\{+3,+2,+1,0,-1,-2,-3\}\,\text{EV}\), resulting in a multi-exposure sequence (MES).
The pseudo ground-truth (GT) image is generated by fusing the MES images using multi-exposure fusion (MEF) techniques, following the strategy introduced in UNICE~\cite{ruodai2025UNICE}. To enhance diversity and quality, we apply multiple MEF algorithms to each MES, producing different MEF results, which are randomly mixed to create additional MEF variations. Finally, we assess the synthesized images using no-reference image quality assessment (NR-IQA) models, including ARNIQA~\cite{agnolucci2024arniqa}, MUSIQ~\cite{ke2021musiq}, CLIP-IQA+~\cite{wang2023clipiqa}, and MANIQA~\cite{yang2022maniqa}. The best-performing image, which achieves the highest average score over these NR-IQA metrics, is selected as the pseudo-GT.

The above process can result in high-quality pseudo-GT images; however, we also need low-quality input images to build the triplet for GICE network training. The MES images synthesized in the above process already contain various degradations in contrast and exposure, but lack structural degradations. One direct solution is to apply the commonly used ESRGAN degradation pipeline \cite{wang2021realesrgan} to the MES images. However, this method generally imposes global structural distortions, which are not well suited to our task.
Empirical observations indicate that darker regions are more susceptible to degradation than brighter areas due to their lower signal-to-noise ratio (SNR), making them more vulnerable to noise and artifacts. Motivated by this, we introduce a luminance-aware structural degradation strategy. Specifically, we first apply a global degradation to the entire image and then select a luminance threshold. Pixels below this threshold undergo additional high-order degradations, thereby simulating the spatially variant degradation patterns commonly observed in real-world conditions.

\begin{figure}[!htbp]
    \centering
    \includegraphics[width=0.85\linewidth]{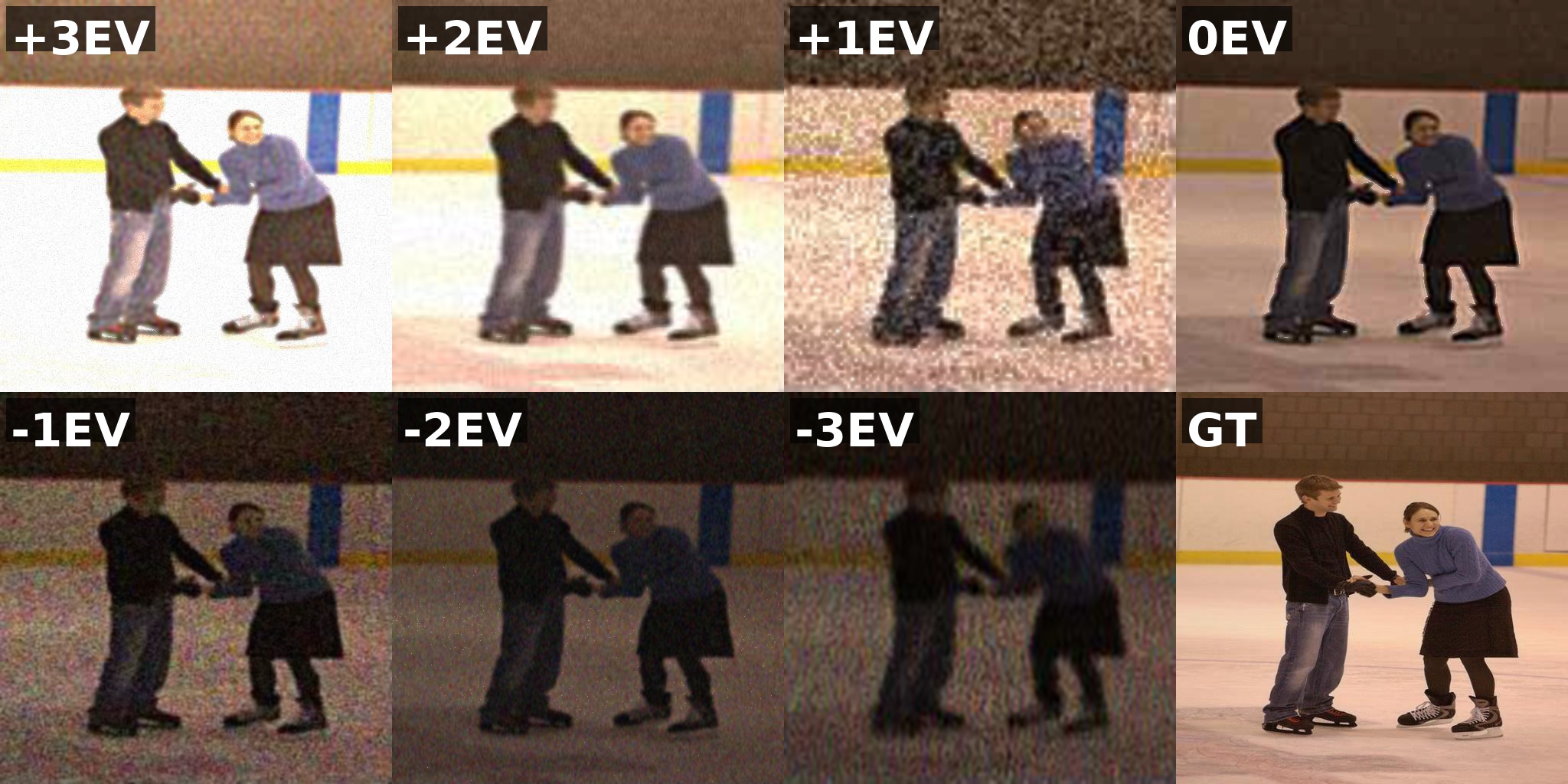}\par\smallskip
    \includegraphics[width=0.85\linewidth]{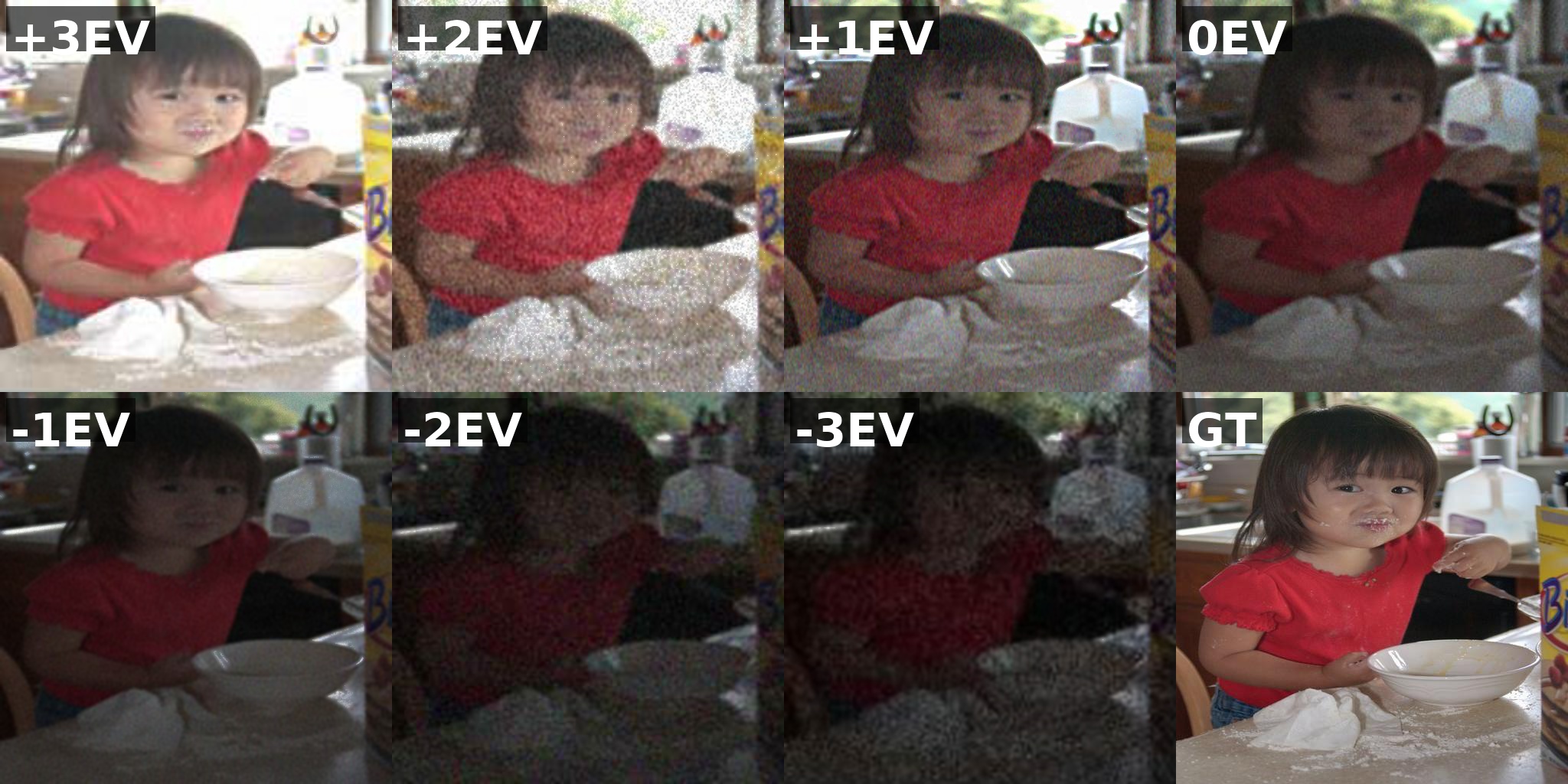}

    \caption{Examples of our dataset. Each group consists of seven degraded multi-exposure images and one pseudo-GT image.}
    \label{fig:dataset}
\end{figure}

Finally, after manually filtering out unsuitable images, such as those of poor quality or calibration targets, we construct a dataset comprising 47,783 groups, each group containing seven degraded images at different exposure levels (\(\pm 3\text{EV}\)) and one pseudo-GT image obtained through multi-exposure fusion (MEF). The statistics of the dataset are summarized in Table~\ref{tab:subdataset_stats}. Fig.~\ref{fig:dataset} presents some examples of our dataset.

\begin{table}[!htbp]
\centering
\caption{Statistics of our constructed training dataset.}
\label{tab:subdataset_stats}
\begin{tabular}{lrrr}
\toprule
Subdataset & Total & Filtered & Retained \\
\midrule
AODRAW       &  7,785 &   457 &  7,328 \\
fivek        &  5,000 &    57 &  4,943 \\
HDRP         &  3,640 &    15 &  3,625 \\
PASCAL-RAW   &  4,259 &     0 &  4,259 \\
PPR10K       & 11,161 &    13 & 11,148 \\
RAISE        &  8,155 &    34 &  8,121 \\
RAW-NOD      &  8,361 &     2 &  8,359 \\
\midrule
OVERALL      & 48,361 &   578 & 47,783 \\
\bottomrule
\end{tabular}
\end{table}

\section{Architecture of the Decomposition Network}
\label{appendix:decomposition_architecture}

This section provides the architectural details of the exposure-aware decomposition network $\mathcal{D}$. The network is designed as a lightweight fully convolutional module that preserves the spatial resolution of the input image. Given an RGB image $I\in[0,1]^{H\times W\times3}$, $\mathcal{D}$ predicts a three-channel exposure-variant component
\begin{equation}
E=\mathcal{D}(I),
\end{equation}
and the corresponding exposure-invariant residual is obtained deterministically as
\begin{equation}
C=I-E.
\end{equation}
Thus, the two components preserve the complete input information by construction.

Specifically, $\mathcal{D}$ consists of four $3\times3$ convolutional layers. Each convolution is preceded by reflection padding of one pixel. Reflection padding avoids introducing artificial constant values near image boundaries and ensures that all intermediate features have the same spatial resolution as the input. The first convolution maps the three-channel input to $N$ feature channels, where $N$ denotes the base channel number. The following two convolutions maintain $N$ channels, and the final convolution projects the features back to three channels. The first three convolutional layers are followed by ReLU activation functions, while a sigmoid function is applied after the final convolution to constrain the predicted exposure-variant component to the range $[0,1]$.

The decomposition process can be written as
\begin{align}
X_1 &= \operatorname{ReLU}\!\left(\operatorname{Conv}_{3\rightarrow N}\!\left(\operatorname{RP}(I)\right)\right), \\
X_2 &= \operatorname{ReLU}\!\left(\operatorname{Conv}_{N\rightarrow N}\!\left(\operatorname{RP}(X_1)\right)\right), \\
X_3 &= \operatorname{ReLU}\!\left(\operatorname{Conv}_{N\rightarrow N}\!\left(\operatorname{RP}(X_2)\right)\right), \\
E &= \operatorname{Sigmoid}\!\left(\operatorname{Conv}_{N\rightarrow 3}\!\left(\operatorname{RP}(X_3)\right)\right),
\end{align}
where $\operatorname{RP}(\cdot)$ denotes reflection padding with a padding size of one pixel. All convolutional layers use a stride of one and no internal zero padding. Consequently, both $E$ and $C$ have the same spatial resolution as the input image.

During training, the two branches of the Siamese decomposition network process observations of the same scene captured at different exposure levels. The two branches share the complete set of parameters of $\mathcal{D}$. At inference time, only a single branch is required, and the decomposition network operates on one input image without requiring a paired observation or exposure metadata. The decomposition network does not independently predict $C$, which removes the ambiguity of estimating two unconstrained components and guarantees the additive relation $I=E+C$.

\section{User Study}
\label{appendix:user_study}
To more comprehensively evaluate the competing image contrast enhancement methods, we conduct a user study on the LLIE, EC and BIE tasks. For each task, we compared both task-specific models and general-purpose approaches.
The task-specific models include DReti++~\cite{yi2025Diff-Retinex++}, Reti-Diff~\cite{he2025Reti-Diff}, and ReDDiT~\cite{Lan2025ReDDiT} for LLIE; Ex-Slot~\cite{jung2025Exposureslot}, CSEC~\cite{li_2024_cvpr_csec}, and CoTF~\cite{li2024cotf} for EC; and CLIP-LIT~\cite{liang2023CLIP-LIT}, RAVE~\cite{Gaintseva2024RAVE}, and ReDDiT~\cite{Lan2025ReDDiT} for BIE. The general-purpose methods include Bi-Bridge~\cite{bibridge2026}, AutoDIR~\cite{jiang2024autodir}, and UNICE~\cite{ruodai2025UNICE}.
In addition, we couple these methods with PiSA-SR~\cite{sun2024pisasr} to further enhance their perceptual quality, with results denoted by ``$\dagger$''. All models are trained on our constructed dataset to ensure a fair and consistent comparison.

For each task, 200 images are randomly sampled from the corresponding evaluation dataset. Each image is processed by all competing methods and the outputs are anonymized and randomly shuffled. Ten volunteers participated in the study. During evaluation, each volunteer was presented with the enhanced images for each sampled image, displayed side-by-side in random order. Each enhanced image was rated on a five-point Likert scale, considering three aspects: contrast improvement, detail restoration, and overall visual quality. All ratings were aggregated and averaged to obtain the final score for each method. Statistical significance was assessed using paired t-tests between methods. This user study complements our quantitative evaluations and offers insights into the real-world perceptual performance of each approach.

The results are summarized in Table~\ref{tab:user_study}. Our method achieves a substantial improvement in perceptual quality, consistently outperforming competing approaches in contrast enhancement, detail restoration, and overall visual appeal. This advantage highlights the effectiveness of a unified training strategy that harmonizes global contrast adjustment with fine-grained detail recovery, enabling robust performance across low-light, exposure correction, and backlit scenarios.

\begin{table}[!t]
\centering
\caption{User study results on LLIE, EC, and BIE tasks. Higher scores indicate better perceptual quality.}
\label{tab:user_study}
\begin{tabular}{llccc}
\toprule
Task & Method & Contrast & Detail & Overall \\
\midrule
\multirow{13}{*}{LLIE}
 & DReti++*   & 2.4 & 2.9 & 2.8 \\
 & DReti++*$\dagger$ & 3.3 & 2.6 & 3.0 \\
 & Reti-Diff*        & 2.9 & 2.3 & 2.9 \\
 & Reti-Diff*$\dagger$       & 2.8 & 3.5 & 3.1 \\
 & ReDDiT*           & 3.3 & 2.6 & 3.0 \\
 & ReDDiT*$\dagger$          & 3.5 & 3.4 & 3.2 \\
 & Bi-Bridge*          & 2.8 & 3.6 & 3.3 \\
 & Bi-Bridge*$\dagger$         & 3.8 & 3.0 & 3.4 \\
 & AutoDIR*          & 2.6 & 3.4 & 3.1 \\
 & AutoDIR*$\dagger$         & 3.6 & 2.7 & 3.3 \\
 & UNICE             & 3.9 & 3.2 & 3.6 \\
 & UNICE$\dagger$            & 3.4 & 3.7 & 3.8 \\
 & GICE (Ours)              & \textbf{4.2} & \textbf{3.9} & \textbf{4.3} \\
\midrule
\multirow{13}{*}{EC}
 & Ex-Slot*          & 3.1 & 2.5 & 2.9 \\
 & Ex-Slot*$\dagger$         & 2.6 & 3.4 & 3.1 \\
 & CSEC*             & 3.3 & 2.5 & 3.0 \\
 & CSEC*$\dagger$            & 2.9 & 3.5 & 3.2 \\
 & CoTF*             & 2.4 & 3.1 & 2.8 \\
 & CoTF*$\dagger$            & 3.3 & 2.6 & 3.0 \\
 & Bi-Bridge*          & 2.6 & 3.5 & 3.3 \\
 & Bi-Bridge*$\dagger$         & 3.9 & 3.0 & 3.5 \\
 & AutoDIR*          & 3.2 & 2.5 & 3.0 \\
 & AutoDIR*$\dagger$         & 2.8 & 3.5 & 3.2 \\
 & UNICE             & 4.0 & 3.2 & 3.7 \\
 & UNICE$\dagger$            & 3.5 & 3.8 & 3.9 \\
 & GICE (Ours)              & \textbf{4.2} & \textbf{4.3} & \textbf{4.3} \\
\midrule
\multirow{13}{*}{BIE}
 & CLIP-LIT*         & 2.3 & 3.0 & 2.7 \\
 & CLIP-LIT*$\dagger$        & 3.2 & 2.5 & 2.9 \\
 & RAVE*             & 3.1 & 2.3 & 2.8 \\
 & RAVE*$\dagger$            & 2.6 & 3.3 & 3.0 \\
 & ReDDiT*           & 3.2 & 2.5 & 2.9 \\
 & ReDDiT*$\dagger$          & 3.4 & 2.7 & 3.1 \\
 & Bi-Bridge*          & 2.7 & 3.5 & 3.2 \\
 & Bi-Bridge*$\dagger$         & 3.5 & 2.7 & 3.2 \\
 & AutoDIR*          & 2.6 & 3.3 & 3.0 \\
 & AutoDIR*$\dagger$         & 3.5 & 2.8 & 3.2 \\
 & UNICE             & 3.8 & 3.0 & 3.5 \\
 & UNICE$\dagger$            & 3.3 & 3.6 & 3.7 \\
 & GICE (Ours)              & \textbf{4.0} & \textbf{4.1} & \textbf{4.1} \\
\bottomrule
\end{tabular}
\end{table}

\FloatBarrier

\clearpage

\section{More Visual Results}
\label{appendix:experiment}
In this section, we provide additional visual results for low-light image enhancement (LLIE), exposure correction (EC), and backlit image enhancement (BIE).

\subsection{More Visual Results for LLIE}

\begin{figure}[!htbp]
    \centering
    \begin{tabularx}{0.95\linewidth}{@{}*{6}{X}@{}}
        Input & ReDDiT* & UNICE & UNICE$\dagger$ & Ours & GT
    \end{tabularx}\par\smallskip
    \includegraphics[width=0.95\linewidth]{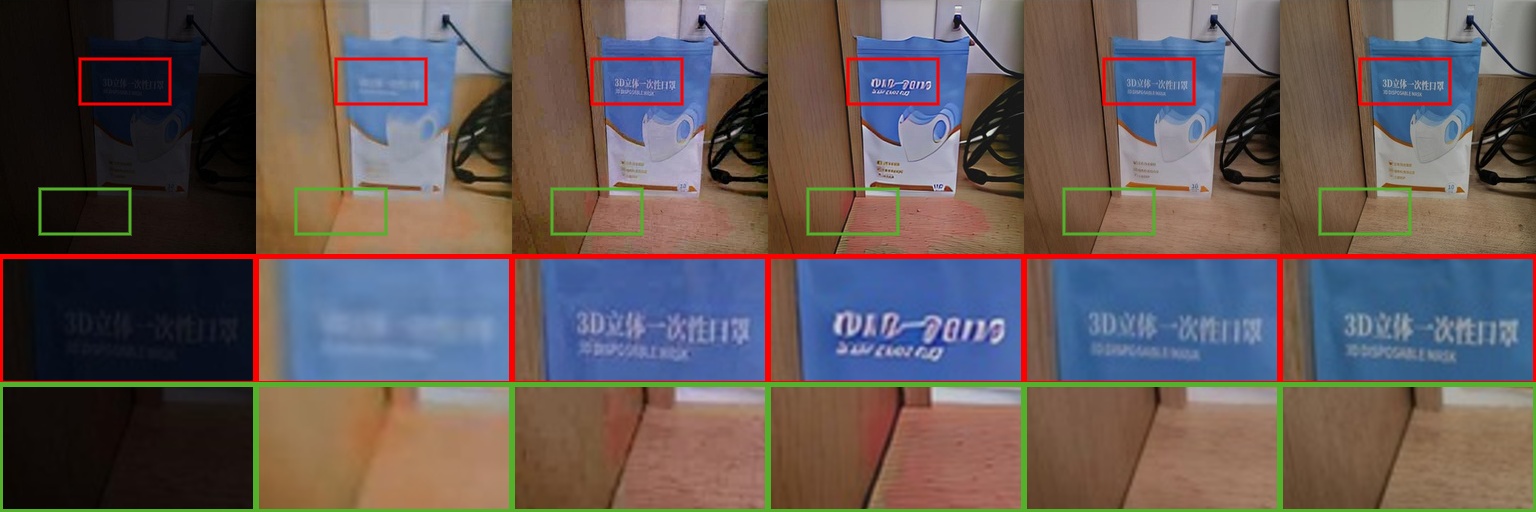}\par\smallskip
    \includegraphics[width=0.95\linewidth]{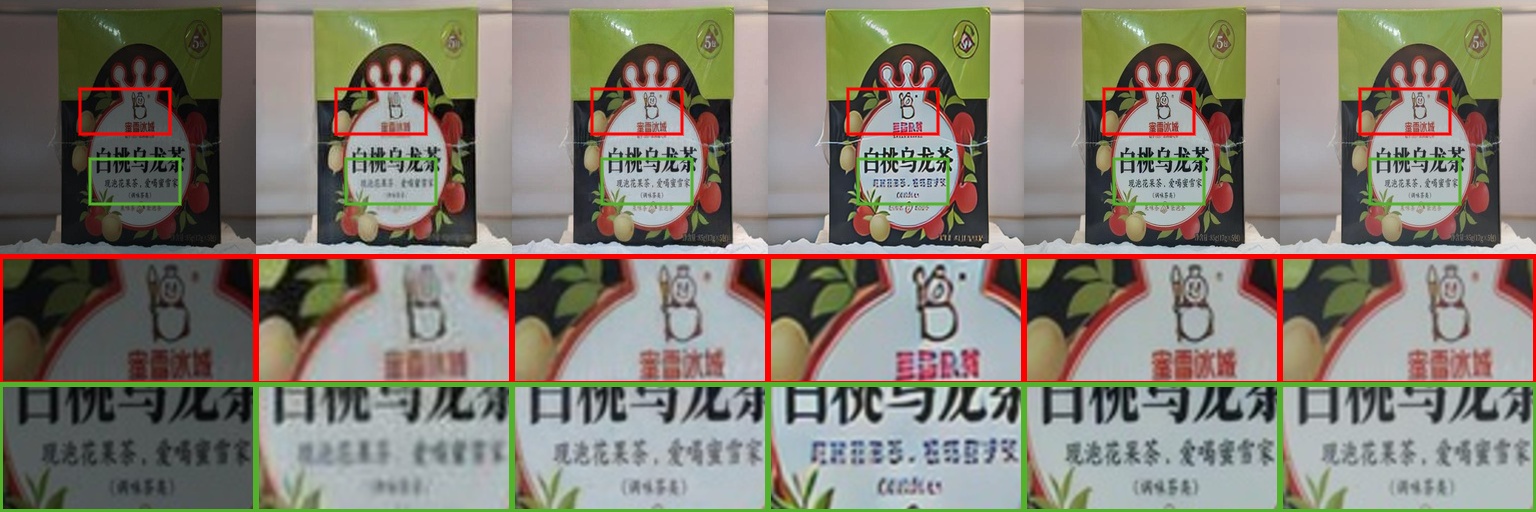}
    \includegraphics[width=0.95\linewidth]{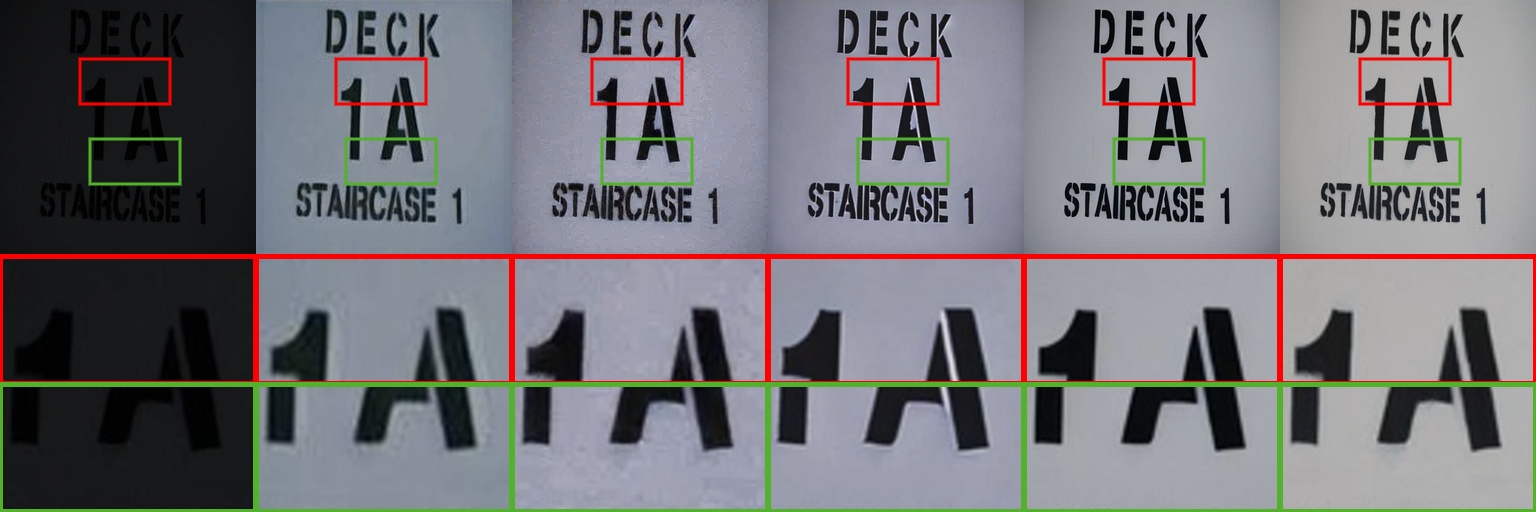}
    \caption{Qualitative comparison of different methods for the LLIE task. Enlarged local regions are highlighted with red and green boxes for better visualization.}
    \label{fig:qualitative_LLIE}
\end{figure}

Fig.~\ref{fig:qualitative_LLIE} presents additional qualitative results for LLIE. The first example is sampled from LSRW~\cite{hai2023r2rnet}, while the last two examples come from UHDLL~\cite{Li2023uhdll}. In all examples, ReDDiT~\cite{Lan2025ReDDiT} produces blurred reconstructions, and UNICE~\cite{ruodai2025UNICE} yields limited clarity. Combining UNICE with PiSA-SR~\cite{sun2024pisasr} sharpens the results but introduces visible distortions due to diffusion hallucination, such as text that is inconsistent with the ground truth in the first two examples and spurious bright edges along the characters in the third example. In contrast, GICE restores sharp and faithful details that are consistent with the ground truth.

\clearpage

\subsection{Additional Visual Results for EC}
\begin{figure}[!htbp]
    \centering
    \begin{tabularx}{\linewidth}{@{}*{6}{>{\centering\arraybackslash}X}@{}}
        Input & CoTF & Ex-Slot & Ex-Slot$\dagger$ & Ours & GT
    \end{tabularx}\par\smallskip
    \includegraphics[width=\linewidth]{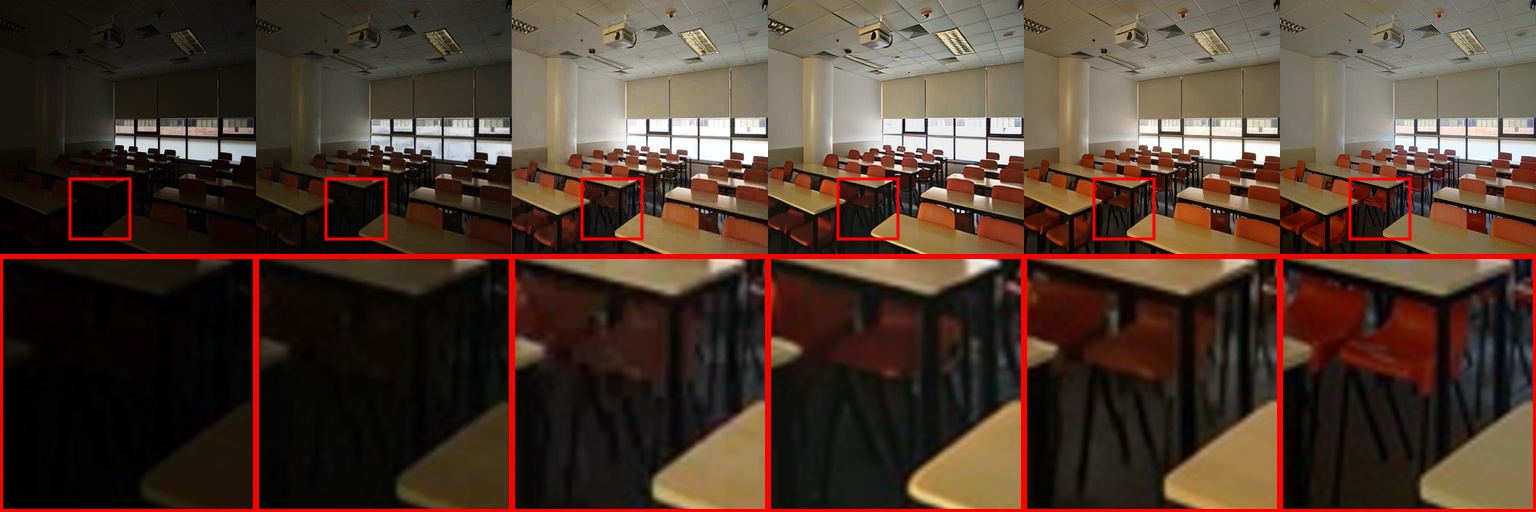}\par\smallskip
    \includegraphics[width=\linewidth]{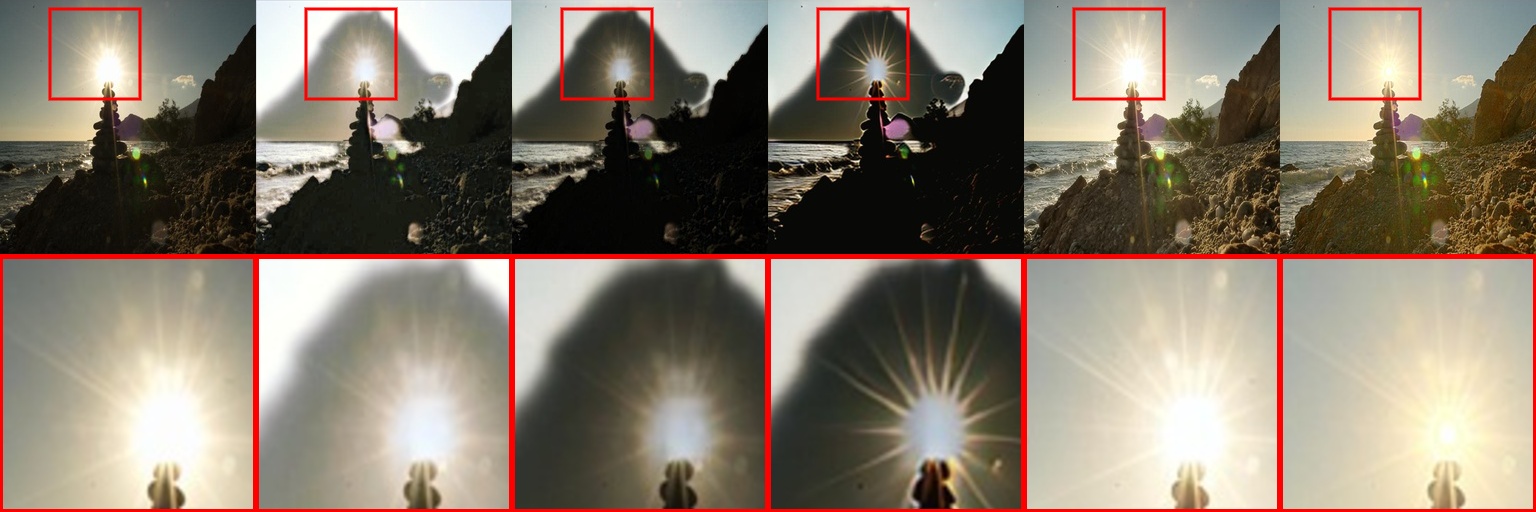}
    \includegraphics[width=\linewidth]{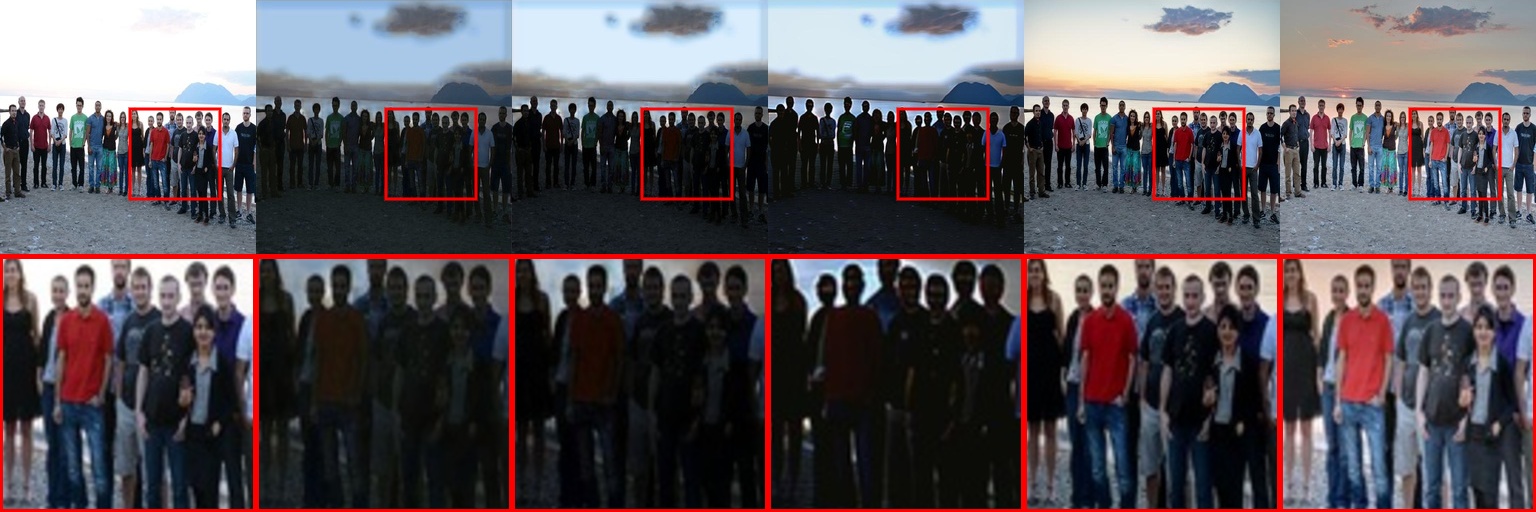}
    \caption{Qualitative comparison of different methods for the EC task. Enlarged local regions are highlighted with red and green boxes for better visualization.}
    \label{fig:qualitative_EC_in_domain}
\end{figure}

Fig.~\ref{fig:qualitative_EC_in_domain} complements Fig.~\ref{fig:qualitative_EC} of the main paper, which compares models trained on our constructed dataset, with baselines trained on SICE~\cite{cai2018sice}. Even with in-domain training, these baselines have difficulty restoring structurally degraded regions, including saturated highlights and noisy dark areas. GICE produces more natural-looking results while maintaining scene structures, complementing the shared-training comparison in the main text.

\clearpage

\subsection{Visual Results for BIE}

\begin{figure}[!htbp]
    \centering
    \begin{tabularx}{\linewidth}{@{}*{6}{>{\centering\arraybackslash}X}@{}}
        Input & RAVE* & ReDDiT* & UNICE & UNICE$\dagger$ & Ours
    \end{tabularx}\par\smallskip
    \includegraphics[width=\linewidth]{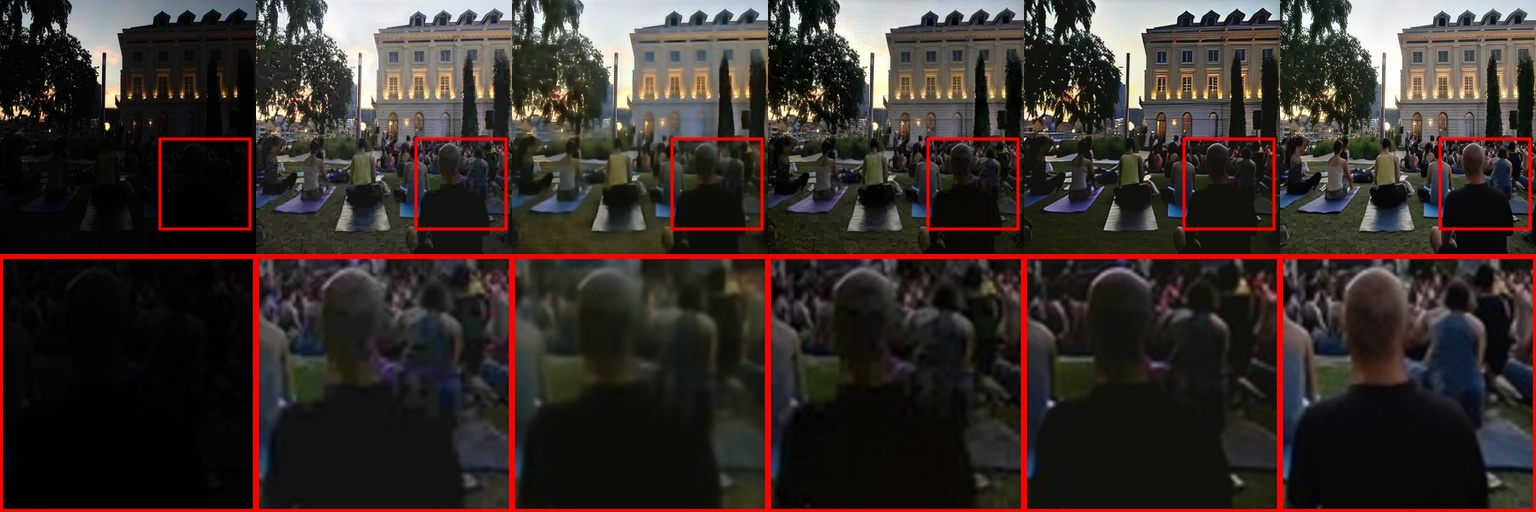}\par\smallskip
    \includegraphics[width=\linewidth]{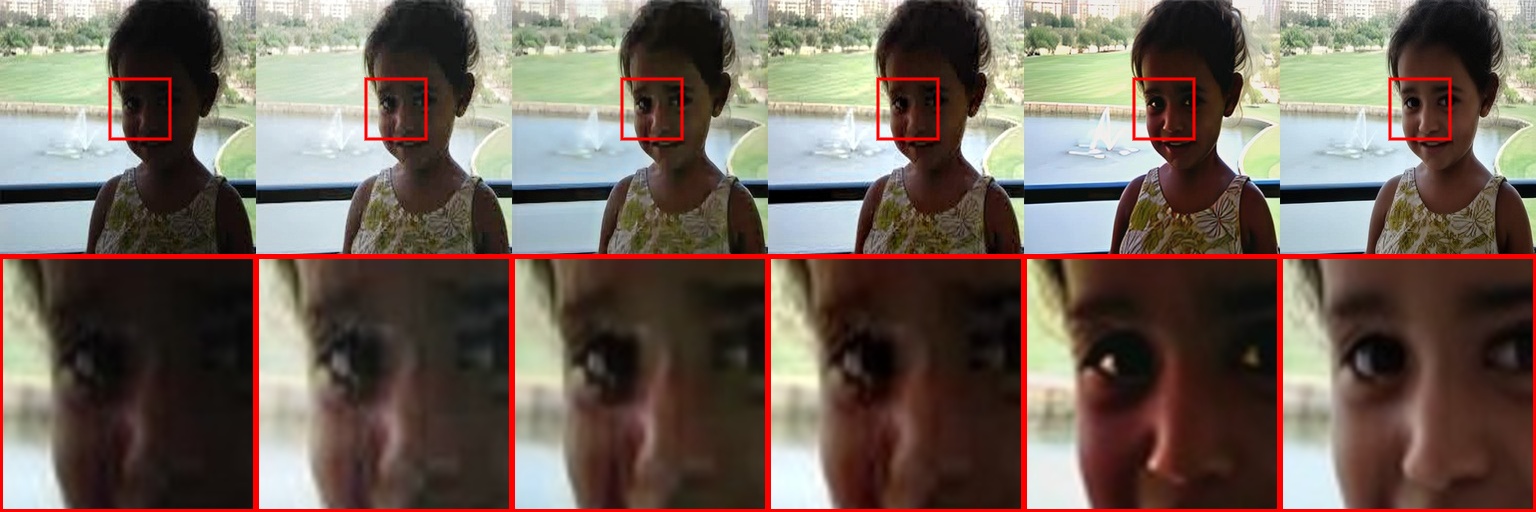}
    \includegraphics[width=\linewidth]{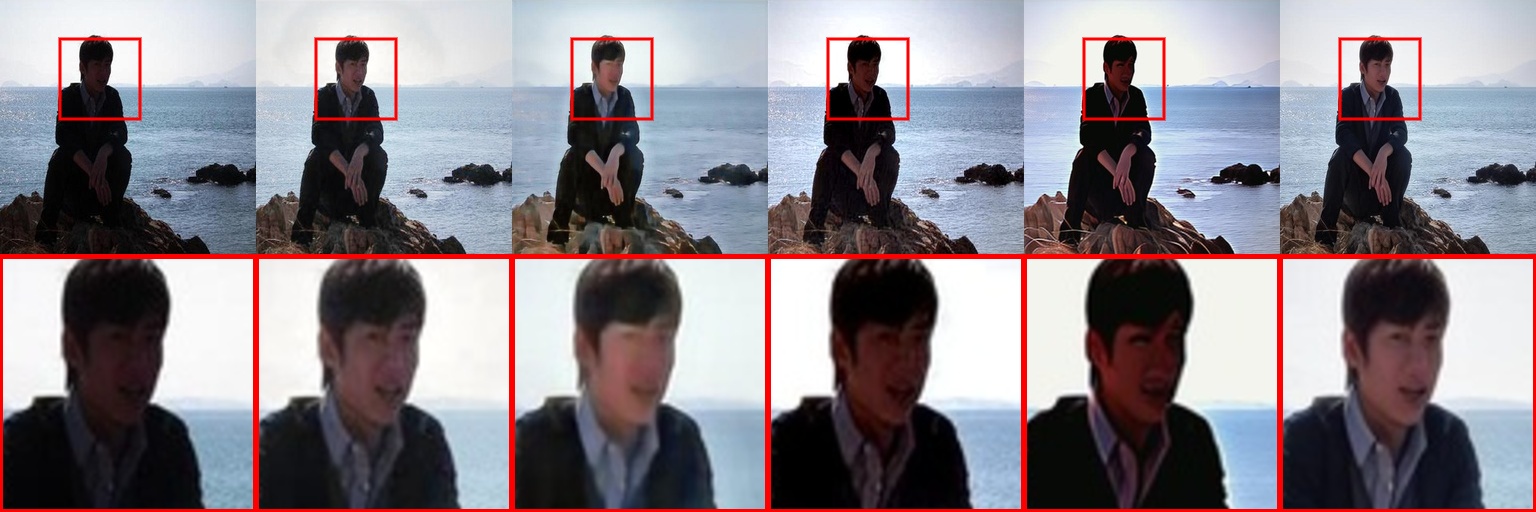}
    \caption{Qualitative comparison of different methods for the BIE task on the Backlit~\cite{liang2023CLIP-LIT} dataset. \textbf{Note that this dataset does not provide GT, and the last column shows our results.} Enlarged local regions are highlighted with red and green boxes for better visualization.}
    \label{fig:qualitative_backlit}
\end{figure}

Fig.~\ref{fig:qualitative_backlit} presents visual comparisons on the Backlit dataset~\cite{liang2023CLIP-LIT}, which does not provide ground-truth. In the first example, our approach produces the most balanced local contrast and avoids over-amplification. In the second example, several baselines (\eg, RAVE*~\cite{Gaintseva2024RAVE}, ReDDiT*~\cite{Lan2025ReDDiT}, UNICE~\cite{ruodai2025UNICE}) noticeably amplify JPEG compression artifacts, while UNICE$\dagger$ only partially recovers fine structures. In contrast, our method yields cleaner textures with stronger detail restoration. In the third example, RAVE*~\cite{Gaintseva2024RAVE} and ReDDiT*~\cite{Lan2025ReDDiT} fail to recover fine details, and UNICE (with or without $\dagger$) suffers from limited visibility, whereas GICE delivers the best perceptual quality.

\clearpage

\section{Effect of Diffusion-Prior Hallucination}
\label{appendix:hallucination}
\begin{figure}[!htbp]
    \centering
    \begin{tabularx}{0.80\linewidth}{@{}*{6}{>{\centering\arraybackslash}X}@{}}
        Input & Ex-Slot & ReDDiT & UNICE & Ours & GT \\
    \end{tabularx}\par\smallskip
    \includegraphics[width=1\linewidth]{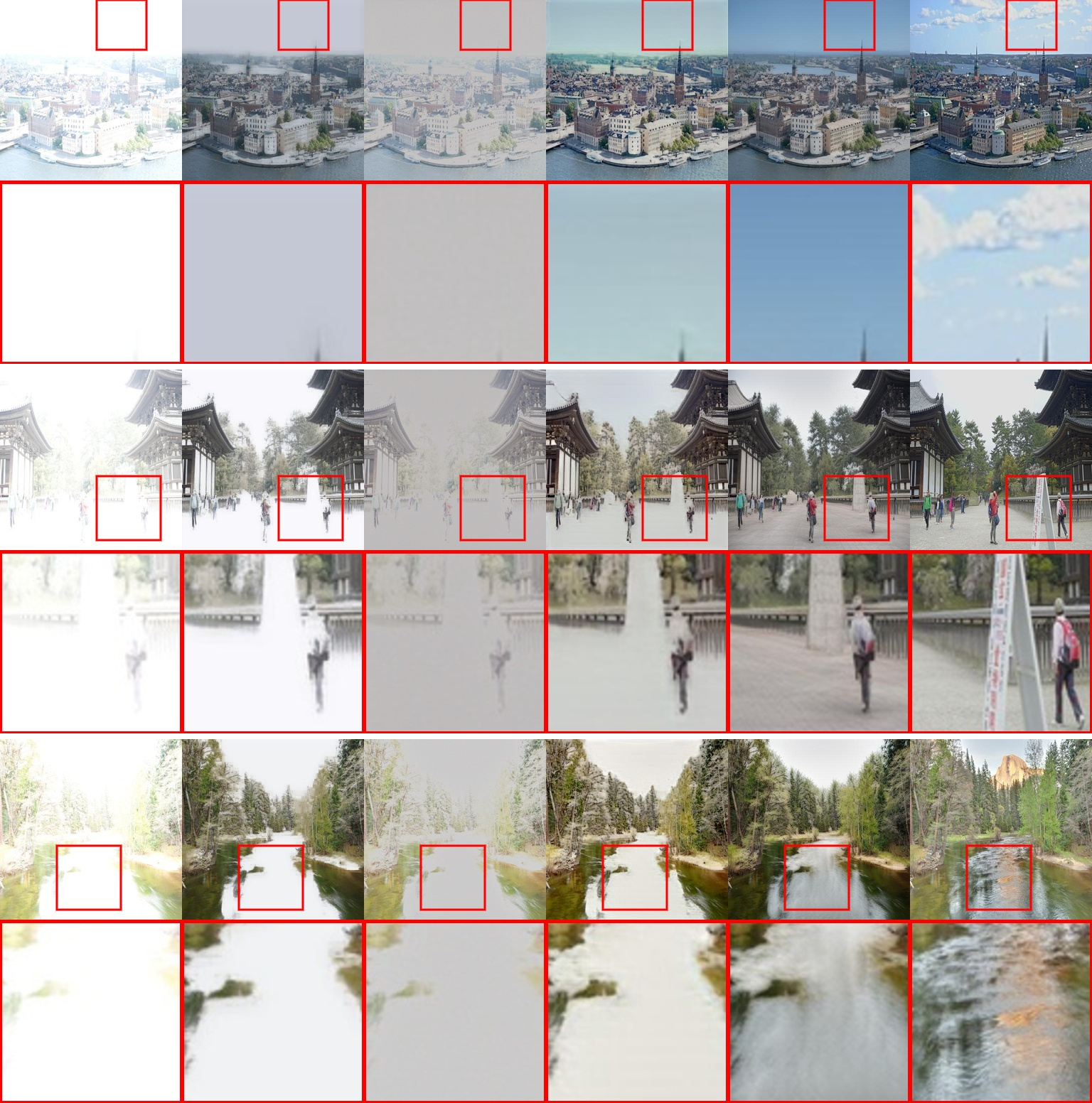}
    \caption{Visual analysis of diffusion-prior hallucination on representative exposure-correction examples. Red boxes indicate the enlarged regions shown beneath each example.}
    \label{fig:hallucination}
\end{figure}

Diffusion priors can potentially introduce content that is not supported by the input. We therefore examine this issue using representative exposure-correction examples in Fig.~\ref{fig:hallucination}. From left to right, each group shows the input, Ex-Slot, ReDDiT, UNICE, our result, and the ground truth; the lower half of each group enlarges the red-box region.

The examples show that the proposed generation process remains strongly constrained by the observed scene. In the first example, GICE restores a clean sky and preserves the skyline and tower geometry, without introducing the conspicuous cloud structures visible in the ground truth but absent from the saturated input. In the second example, GICE recovers the pavement, tree trunk, railing, and the person-like foreground structure at locations consistent with the input. Although the ground truth contains an additional signboard that is largely unobservable in the over-exposed input, GICE does not fabricate this missing object. In the third example, GICE reconstructs the river region with spatially coherent shading while maintaining the shoreline and surrounding vegetation. The recovered water texture is smoother than the ground truth, but no salient new object or geometric structure is generated. In contrast, the other compared methods fail to recover these clipped regions, often producing visually unnatural content and noticeable artifacts. These observations indicate that hallucination, when present, is limited mainly to low-amplitude appearance differences in severely clipped regions, rather than changes to scene layout or object geometry.

\section{Complexity Analysis}
\label{appendix:complexity}

We compare the complexity of GICE with those diffusion-based approaches (modified and re-trained by us, marked with ``*''), including DiffLL~\cite{jiang2023diffll}, DReti++~\cite{yi2025Diff-Retinex++}, Reti-Diff~\cite{he2025Reti-Diff}, ReDDiT~\cite{Lan2025ReDDiT}, Bi-Bridge~\cite{bibridge2026}, AutoDIR~\cite{jiang2024autodir}, Multinex~\cite{multinex2026}, and UNICE~\cite{ruodai2025UNICE}, as well as their variants combined with PiSA-SR~\cite{sun2024pisasr} (marked with $\dagger$). As shown in Table~\ref{tab:efficiency}, GICE has a reasonable number of parameters (inherited from its SD-Turbo backbone) and memory usage and shows the fastest speed. This is primarily because it adopts a single-step diffusion process, whereas many competing methods rely on multiple steps or iterative refinement stages, which substantially increase computational cost. When PiSA-SR~\cite{sun2024pisasr} is integrated, these methods become even more resource-intensive.
Overall, GICE provides a favorable trade-off between complexity and performance, making it well-suited for practical scenarios.

\begin{table}[!htbp]
\centering
\caption{Complexity comparison between GICE and those diffusion-based methods. For ReDDiT*, FPS is computed using the 2-step variant. For methods Multinex, UNICE and AutoDIR, we average their runtime on a test set to calculate FPS.}
\label{tab:efficiency}
{\setlength{\tabcolsep}{4pt}
\small
\begin{tabular}{lcccc}
\toprule
Method & Steps & Parameters & Mem. (GB) & FPS \\
\midrule
DiffLL* & 10 & 1.2B & 6.8 & 0.49 \\
DiffLL*$\dagger$ & 11 & 2.3B & 6.8 & 0.46 \\
DReti++* & 5 & 1.2B & 6.8 & 1.03 \\
DReti++*$\dagger$ & 6 & 2.3B & 6.8 & 0.89 \\
Reti-Diff* & 4 & 1.2B & 6.8 & 1.25 \\
Reti-Diff*$\dagger$ & 5 & 2.3B & 6.8 & 1.05 \\
ReDDiT* & 2--8 & 1.2B & 6.8 & 2.52 \\
ReDDiT*$\dagger$ & 3--9 & 2.3B & 6.8 & 1.83 \\
Bi-Bridge* & 4 & 1.2B & 6.7 & 1.25 \\
Bi-Bridge*$\dagger$ & 5 & 2.3B & 6.9 & 1.07 \\
AutoDIR & 50--350 & 1.2B & 26.2 & 1.09 \\
AutoDIR$\dagger$ & 51--351 & 2.3B & 26.2 & 0.94 \\
Multinex & 1 & 7.0B & 28.4 & 0.86 \\
Multinex$\dagger$ & 2 & 8.1B & 28.4 & 0.74 \\
UNICE & 4 & 2.2B & 8.3 & 0.67 \\
UNICE$\dagger$ & 5 & 3.3B & 8.3 & 0.61 \\
Ours & 1 & 1.1B & 6.9 & 5.36 \\
\bottomrule
\end{tabular}
}
\end{table}

\clearpage
\pdfbookmark[1]{References}{references}

\end{document}